\documentclass{article}
\usepackage{microtype,graphicx,booktabs,hyperref}

\usepackage[preprint]{icml2027}
\usepackage[T1]{fontenc}
\usepackage{amsmath,amssymb,mathtools,amsthm,multirow,array,tabularx}
\newtheorem{theorem}{Theorem}[section]
\newtheorem{proposition}[theorem]{Proposition}

\theoremstyle{definition}

\theoremstyle{remark}

\icmltitlerunning{TARA: The Implicit Weights in Products of Anomaly Scores}
\usepackage{tikz}

\graphicspath{{figures/}}
\begin{document}
\hypersetup{
  pdftitle={TARA: The Implicit Weights in Products of Anomaly Scores},
  pdfauthor={Joongwon Chae, Lihui Luo, Yang Liu, Yiyi Cai, Roger Guangxuan Liu, Wenjie Li, Peiwu Qin, Ilmoon Chae, Runming Wang},
  pdfkeywords={Industrial anomaly detection, computer vision, evaluation}
}
\twocolumn[
\thispagestyle{plain}
\vskip 0.2in
\begin{center}
{\Large\bf TARA: The Implicit Weights in Products of Anomaly Scores\par}
\vspace*{20pt}
{\large\lineskip .5em
\begin{tabular}[t]{@{}c@{}}
Joongwon Chae$^{1,2,*}$ \quad Lihui Luo$^{1,*}$ \quad Yang Liu$^{1}$ \quad Yiyi Cai$^{1}$ \quad Roger Guangxuan Liu$^{1}$\\
Wenjie Li$^{3}$ \quad Peiwu Qin$^{4}$ \quad Ilmoon Chae$^{2,\dagger}$ \quad Runming Wang$^{1,\dagger}$\\[0.4em]
{\normalsize $^{1}$Tsinghua University, China \quad $^{2}$RatelSoft, Republic of Korea}\\
{\normalsize $^{3}$Shanghai Innovation Institute, China \quad $^{4}$Chinese Medicine Guangdong Laboratory, China}\\[0.2em]
{\small $^{*}$Equal contribution \quad $^{\dagger}$Corresponding authors: \texttt{runmingwang@sz.tsinghua.edu.cn}, \texttt{ilmoon.chae@ratelsoft.co.kr}}\\
{\small Code: \url{https://github.com/jw-chae/TARA}}
\end{tabular}\par}
\vskip .5em
\vspace*{12pt}
\end{center}
]
\thispagestyle{plain}
\makeatletter\global\icml@noticeprintedtrue\makeatother
\begin{abstract}
Industrial anomaly detectors must identify defective items and localize defective pixels using only normal reference images. Without defect labels to learn fusion weights, many detectors multiply anomaly signals at inference time. Multiplication appears weight-free, yet to first order it weights each standardized score by its relative variation on normal images, $\sigma/m$, the standard deviation divided by the median. Even when two scores rank all images identically, a score with a high normal baseline receives little implicit weight and cedes the final ranking to the other signal. We isolate this effect with rank-preserving controls and predict product AUROC from factor AUROCs and class correlations without fitted parameters across industrial, medical, and tabular benchmarks. Guided by this insight, we introduce Tail-Aware Reference Anchoring (TARA), a training-free detector that stretches upper-tail map responses and removes normal baselines before multiplying a cross-encoder verification signal. Across seven detection and localization metrics, TARA ranks first overall among 12 configurations on both MVTec AD and VisA, and reaches 97.55\% item AUROC on Real-IAD.
\end{abstract}

\section{Introduction}

Industrial anomaly detection identifies defective items and localizes defective pixels using only normal reference images. Benchmarks such as MVTec AD \citep{bergmannMVTecADComprehensive2019}, KolektorSDD2 (KSDD2; \citealp{bozic2021mixed}), VisA \citep{zou2022spot}, and Real-IAD \citep{wang2024realiad} evaluate detectors across seven image- and pixel-level metrics, led by threshold-free rankings such as AUROC. Prior work focuses on feature representations and normal modeling, from multi-class reconstruction networks such as Dinomaly \citep{guo2025dinomaly} to training-free memory detectors such as PatchCore \citep{roth2022patchcore} and ProCon \citep{chae2026procon}. Yet inference-time scoring also governs final accuracy: once anomaly maps and auxiliary checks are computed, a detector must combine them without defect labels to learn fusion weights.

Without defect labels, detectors routinely multiply positive anomaly signals at inference time. PatchCore multiplies its maximum patch distance by a local neighborhood density correction \citep{roth2022patchcore}, STFPM multiplies teacher-student discrepancy maps across layers \citep{wang2021stfpm}, and multi-encoder detectors multiply primary map scores by cross-encoder checks. Multiplication needs no tuned weights and thus looks neutral. Does a score with strong standalone ranking keep its influence in a product?

\begin{figure*}[t]
\centering
\includegraphics[width=0.78\textwidth]{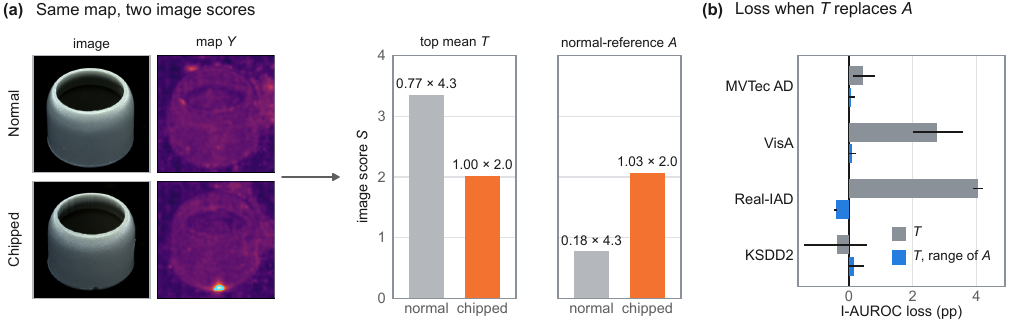}
\caption{Standalone ranking versus implicit weight in a score product. (a) On the same Real-IAD anomaly map $Y$ (cyan marks the chip), the reference-scaled top mean $T/\max_k T_k$ (labeled top mean $T$) and normal-reference score $A$ both rank the chipped block above the normal block, yet multiplying by the same auxiliary factor inverts $T$ while preserving $A$. (b) Image AUROC loss when $T/\max_k T_k$ replaces $A$ in TARA (gray), and remaining loss after assigning $A$'s sorted values to $T$'s category ranks (blue; 95\% bootstrap CIs).}
\label{fig:same}
\end{figure*}

\begin{figure*}[t]
\centering
\includegraphics[width=0.80\textwidth]{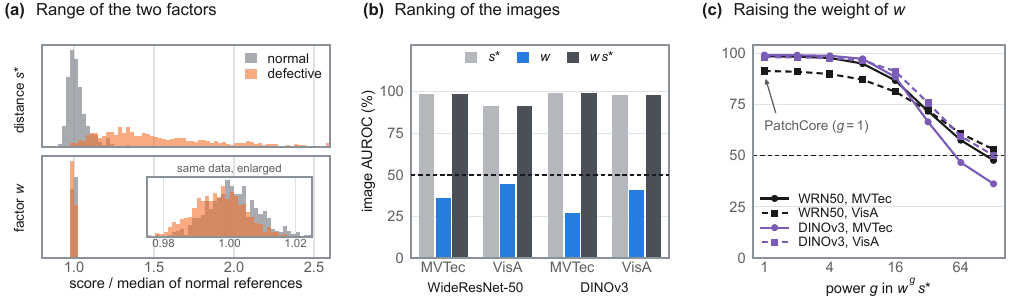}
\caption{PatchCore. (a) Distance $s^*$ and correction $w$ divided by their normal medians on MVTec AD (WideResNet-50, categories pooled). (b) Mean image AUROC across categories. The dashed line marks chance. (c) A positive power $g$ preserves the ranking of $w$ and multiplies its contribution to the log product by $g$.}
\label{fig:key}
\end{figure*}

We show that multiplication is already a weighted combination. Near the normal median $m$, taking logarithms turns a product into a weighted sum of standardized scores with first-order weights $\sigma/m$, the normal standard deviation divided by the median (Section~\ref{sec-weight}). This single weight explains two opposite outcomes. In PatchCore, the density correction ranks below chance (27.17--44.35\% AUROC), yet varies so little on normal images that its small $\sigma/m$ weight leaves fused AUROC nearly intact (Figure~\ref{fig:key}a,b; Section~\ref{sec-stfpm}). Conversely, a strong score loses influence when a high normal baseline inflates $m$. On the Real-IAD map $Y$ in Figure~\ref{fig:same}a, both the scaled top-1\% mean $T$ ($1.30\times$ chip-to-normal ratio) and normal-reference score $A$ ($5.72\times$) rank the chipped block first. Multiplied by the same auxiliary factor ($2.0$ chipped vs.\ $4.3$ normal), $T$ inverts and per-view image AUROC drops across all 30 categories by 4.06 points on average (Figure~\ref{fig:same}b). Matching $A$'s value distribution on $T$'s ranks removes this loss, whereas adding a constant to $A$ preserves every standalone pair order yet costs 2.32 points (Section~\ref{sec-method}).

Guided by these insights and normalization controls, we introduce Tail-Aware Reference Anchoring (TARA), a training-free detector for industrial anomaly detection and localization (Section~\ref{sec-method}). TARA stretches upper-tail responses in a multi-layer DINOv2 map $Y$ and anchors $A$ to excess over normal references before multiplying a frozen DINOv3 check $f$, preserving primary-map influence while suppressing multi-view false peaks.

We make three contributions:

\textbf{Quantifying implicit weights.} Raw products weight standardized scores by $\sigma/m$ to first order and by normal log-score SD in log space. Rank-preserving controls isolate weighting from ranking and explain factor sensitivity in PatchCore and STFPM (Sections~\ref{sec-weight} and~\ref{sec-stfpm}).

\textbf{Predicting fusion and choosing rules.} From factor AUROCs and class correlations, our Gaussian model predicts product AUROC within 0.19, 0.41, and 0.66 points MAE on 60 industrial, 60 medical, and 920 tabular products, picks product or z-score sum in 58 of 60 cases, and shows z-score sums are minimax without labels (Sections~\ref{sec-weight}--\ref{sec-test}).

\textbf{Tail-Aware Reference Anchoring (TARA).} Across seven detection and localization metrics, TARA ranks first overall (and on image and pixel means separately) among 12 configurations on MVTec AD (93.11\% mean, 100.00\% image AUROC) and VisA (88.79\% mean, 99.02\% image AUROC; Appendix~\ref{app-overall}), while reaching 97.55\% item AUROC on Real-IAD (vs.\ 96.28\% for unfused top mean) and 95.43\% image AUROC on KSDD2.

\section{Related Work}
\label{sec-related}

\paragraph{Inference-time scoring in anomaly detection.}
Reconstruction detectors such as Dinomaly \citep{guo2025dinomaly} improve multi-class modeling, while memory detectors match patches to stored normal features or model their distribution \citep{cohen2020spade,defard2021padim,roth2022patchcore}. Later work handles noisy references \citep{jiang2022softpatch,chae2026composition}, missing near-defect normal context \citep{chae2026remains}, few references \citep{fang2023fastrecon,xie2023graphcore}, and subspaces \citep{lendering2026subspacead}, often on frozen transformers \citep{dosovitskiy2021vit,oquab2023dinov2,simeoni2025dinov3}. Across multiple category detectors, GCR \citep{chae2026gcr} routes images via patch similarity. We study how a scoring rule changes the ranking with the feature maps held fixed.

\paragraph{Combining anomaly scores.}
Product and sum rules assume comparable, calibrated inputs \citep{kittler1998combining}, and the AUROC-optimal linear combination for Gaussian markers is known \citep{su1993linear}. Biometric and vision score fusion studies how expert correlation and variance govern linear combinations \citep{poh2005correlation} and learns nonlinear calibrations from labeled data \citep{ma2013calibration}. Outlier ensembles address mismatched scales \citep{kriegel2011unifying,zimek2013ensembles} and detector selection \citep{rayana2016less,zhao2019lscp}, while \citet{chae2026structcore} match normal standard deviations before summing two scores. We recover the implicit weights of raw products and estimate how AUROC changes when the combination rule changes.

\section{The Weight of a Factor}
\label{sec-weight}

\subsection{A Product Is a Weighted Sum to First Order}

Taking logarithms turns the ratio comparisons from the Introduction into differences, making each factor's weight explicit.
Let $s_1,\dots,s_J$ be positive scores of an image, and let $m_j$ and $\sigma_j$ be the median and the standard deviation of $s_j$ over clean reference images.
The logarithm keeps the order of the product and has the first-order expansion $\log s_j \approx \log m_j + (s_j-m_j)/m_j$ around $m_j$. In terms of the standardized scores $z_j=(s_j-m_j)/\sigma_j$ this gives
\begin{equation}
\label{eq-loglin}
\log \prod_j s_j \;\approx\; \sum_j \log m_j + \sum_j c_j\, z_j,
\qquad c_j = \frac{\sigma_j}{m_j}.
\end{equation}
To first order, a product ranks images like a weighted sum of standardized scores. The weight $c_j$ is a median-based coefficient of variation on clean references.
The neglected terms are of the order $(c_j z_j)^2$, so the expansion holds if every score stays close to its normal level. On the products of Section~\ref{sec-test}, ranking by the right-hand side instead changes AUROC by 0.06 points on average and by at most 0.22.
When a score varies widely relative to its median, defining $q_j = \mathrm{SD}_{\mathrm{ref}}(\log s_j)$ and $u_j = (\log s_j - \log m_j)/q_j$ gives the exact identity $\log \prod_j s_j = \sum_j \log m_j + \sum_j q_j u_j$, where $q_j$ agrees with $c_j$ to first order. Substituting $q_j$ into Eq.~(\ref{eq-pred}) removes the first-order log-linearization error while still relying on the Gaussian AUROC approximation.
Multiplying a score by a constant leaves its weight unchanged. Adding a constant lowers it, and subtracting one raises it.

\subsection{The AUROC of a Product}

The weights predict how well a product ranks images.
Suppose the $z_j$ are jointly Gaussian with unit variances and correlation matrix $R$ in both classes. If the mean of $z_j$ shifts by $d_j$ from normal to defective images, its AUROC is $\Phi(d_j/\sqrt2)$. The linear approximation in Eq.~(\ref{eq-loglin}) has
\begin{equation}
\label{eq-pred}
\mathrm{AUROC} = \Phi\!\left(\frac{c^{\top} d}{\sqrt{2\,c^{\top}\! R\, c}}\right).
\end{equation}
We obtain $d_j$ from the measured AUROC of the score, $c_j$ from the clean references, and $R$ from the ranks within each class. Nothing is fitted to the product.

Without a constraint on their signs, the best weights are proportional to $R^{-1}d$ \citep{su1993linear}.
A product is good if its coefficients of variation happen to be close to them, and nothing in its construction ensures that they are.

\subsection{Removing an Offset}
\label{sec-offset}

Many normalizations subtract a reference value before the score is multiplied. This raises the weight of the score. An exact identity describes the effect on each pair of images.
\begin{proposition}
\label{prop-offset}
Let an image have a score $a$, a factor $f$ and an additive term $b$, and let $S_\delta=(a+\delta)f+b$ for a constant $\delta\ge 0$. For a defective image $p$ and a normal image $n$, the margin $M_\delta=S_\delta(p)-S_\delta(n)$ satisfies
\begin{equation}
\label{eq-margin}
M_\delta = M_0 + \delta\,\bigl(f_p - f_n\bigr).
\end{equation}
Increasing $\delta$ can invert a correctly ordered pair only if $f_p<f_n$ and can repair an inverted pair only if $f_p>f_n$. As $\delta\to\infty$, all pairs with $f_p\ne f_n$ are ordered by $f$ alone.
\end{proposition}
The identity follows by expanding $S_\delta$.
An offset hands the ranking to the other factor. Removing it, which we call \emph{anchoring} the score, should help if the anchored score is clearly the better one and hurt if it is the weaker one.

\subsection{Weights without Labels}

The best weights depend on the separations $d_j$, which need labels. What should one do without them?
\begin{proposition}
\label{prop-equal}
Let $d_j\ge 0$, let all correlations equal $\rho$ with $R$ positive definite, and suppose it is unknown which separation belongs to which score. Among all nonnegative weights, equal weights maximize the smallest value that Eq.~(\ref{eq-pred}) takes over the permutations of $d$.
\end{proposition}
\begin{proof}
Eq.~(\ref{eq-pred}) does not change if $c$ is scaled, so let $\sum_j c_j=J$. The smallest numerator over the permutations is at most their average, $\sum_j d_j$, with equality for equal weights. The quadratic form $c^{\top}\!Rc=(1-\rho)\sum_j c_j^2+\rho J^2$ is smallest for equal weights.
\end{proof}
Equal weights correspond to the sum of reference z-scores,
\begin{equation}
\label{eq-zsum}
S_{\mathrm{sum}} = \sum_j \frac{s_j-\mu_j}{\sigma_j},
\end{equation}
where $\mu_j$ is the reference mean. This rule needs only normal samples. Known quality differences break this symmetry.

StructCore's scale matching \citep[Eqs.~11--12]{chae2026structcore} gives this ranking for two scores within a category when both standard deviations are positive and the numerical stabilizer is set to zero. Indeed, $s_1+(\sigma_1/\sigma_2)s_2$ differs from $\sigma_1 S_{\mathrm{sum}}$ by a constant. Proposition~\ref{prop-equal} gives conditions under which this choice is minimax.

\section{Products of Detectors}
\label{sec-test}

\begin{figure*}[t]
\centering
\includegraphics[width=0.80\textwidth]{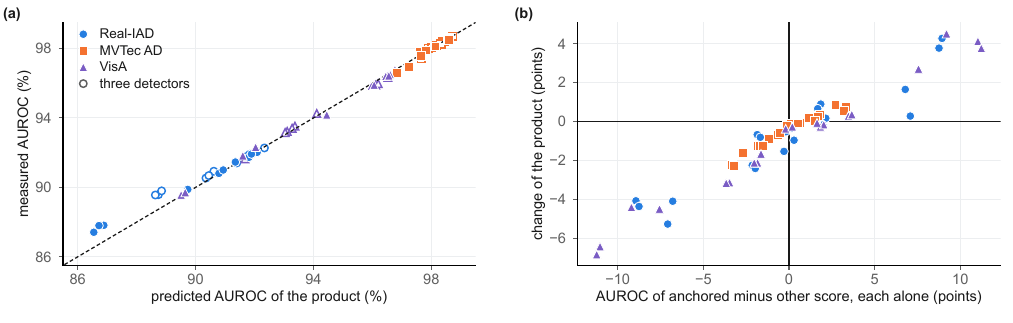}
\caption{Products of detectors. (a) AUROC of 60 products as predicted by Eq.~(\ref{eq-pred}) and as measured. Filled markers are products of two detectors and open markers of three. The dashed line marks equality, and no constant was fitted. (b) Change in the AUROC of a product of two when the reference median is subtracted from one score, for all 60 ordered pairs. The horizontal axis shows how much better the anchored detector ranks images alone. All values are means over the categories of a benchmark.}
\label{fig:weights}
\end{figure*}

\begin{table*}[t]
\centering
\caption{Products of two or three detectors, as means over all combinations. \emph{Error} is the mean absolute error of the AUROC predicted by Eq.~(\ref{eq-pred}) in points, with the weights from clean references and with equal weights. \emph{Best one} is the best detector of each combination alone (\%). \emph{Gain} is sum minus product in points, with 95\% intervals over categories. \emph{Largest loss} is the largest deficit against the best detector of a combination, in points.}
\label{tab-sum}
\small
\setlength{\tabcolsep}{6pt}
\begin{tabular}{@{}lccccccccc@{}}
\toprule
& & \multicolumn{2}{c}{Error of the formula} & \multicolumn{3}{c}{AUROC} & & \multicolumn{2}{c}{Largest loss} \\
\cmidrule(lr){3-4}\cmidrule(lr){5-7}\cmidrule(l){9-10}
Benchmark & Products & Weights $c_j$ & Equal & Best one & Product & Sum & Gain & Product & Sum \\
\midrule
\multicolumn{10}{@{}l}{\emph{Two detectors}} \\
MVTec AD & 10 & 0.10 & 0.30 & 98.10 & 97.87 & \textbf{98.12} & $+0.25$ {\scriptsize[0.07, 0.49]} & 0.85 & 0.21 \\
VisA & 10 & 0.15 & 1.02 & \textbf{95.48} & 93.87 & 94.80 & $+0.93$ {\scriptsize[0.51, 1.36]} & 4.71 & 1.96 \\
Real-IAD views & 10 & 0.34 & 1.03 & 91.16 & 90.19 & \textbf{91.21} & $+1.02$ {\scriptsize[0.77, 1.30]} & 4.39 & 1.10 \\
\midrule
\multicolumn{10}{@{}l}{\emph{Three detectors}} \\
MVTec AD & 10 & 0.07 & 0.26 & 98.34 & 98.19 & \textbf{98.41} & $+0.22$ {\scriptsize[0.03, 0.47]} & 0.42 & 0.06 \\
VisA & 10 & 0.15 & 1.10 & \textbf{96.05} & 94.41 & 95.40 & $+0.99$ {\scriptsize[0.49, 1.52]} & 2.96 & 1.55 \\
Real-IAD views & 10 & 0.36 & 0.95 & 91.56 & 90.85 & \textbf{91.81} & $+0.97$ {\scriptsize[0.68, 1.31]} & 2.24 & 0.47 \\
\bottomrule
\end{tabular}
\end{table*}

On Real-IAD we form all 10 pairs and 10 triples from archived view scores of five training-free detectors. Two use ProCon's local reconstruction residual \citep{chae2026procon} at 392 and 896 pixels; the others use PatchCore with WideResNet-50, AnomalyDINO \citep{damm2025anomalydino} and a memory of CLIP features \citep{radford2021clip}.
On MVTec AD \citep{bergmannMVTecADComprehensive2019} and VisA \citep{zou2022spot} we use five detectors with different encoders, namely DINOv2, DINOv3, CLIP, a supervised ViT-B/16 and WideResNet-50. Each has one memory for all categories of a benchmark and scores a patch by its reconstruction from five references \citep{chae2026procon}. This gives 10 pairs and 10 triples per benchmark.
All statistics are computed within a category, and AUROC is averaged over categories.
Clean training images serve as references, and their own patches, or all views of the same item, are excluded from the memory when they are scored.

\subsection{The Formula Is Accurate}

Figure~\ref{fig:weights}(a) compares predicted and measured AUROC. The mean absolute error lies between 0.07 and 0.36 points (Table~\ref{tab-sum}), and the largest error of any product is 1.08 points.
The coefficients of variation carry this accuracy, since equal weights raise the mean error by a factor of 4.0.
Simpler guesses are worse. The mean AUROC of the factors misses the product by 1.12 points, the AUROC of the best factor by 1.07, and the formula without the correlations by 2.56.

The weights differ widely between detectors, from 0.05 for ProCon to 0.23 for AnomalyDINO on Real-IAD and from 0.03 for CLIP to 0.11 for WideResNet-50 on VisA. A raw product of ProCon and AnomalyDINO thus gives five times more weight to the weaker detector.

\paragraph{Anchoring helps the better score.}
Figure~\ref{fig:weights}(b) shows what happens when the offset of one score is removed.
The rank correlation between quality gap and change is 0.94 on Real-IAD, 0.99 on MVTec AD and 0.98 on VisA.
Anchoring the weaker detector lowers AUROC in all 30 cases. Anchoring the better one pays when it is clearly better. Two detectors of similar quality complement each other, and both should keep their weight.

\paragraph{Medical images.}
We test Eq.~(\ref{eq-pred}) unchanged on brain MRI, liver CT and retinal OCT \citep{bao2024bmad}, where the five detectors span 56 to 95\% AUROC (Appendix~\ref{app-medical}). Across 60 products, MAE is 0.41 points versus 0.55 for equal weights (Table~\ref{tab-medical}), because normal variations are similar across detectors there. Raising one score in each pair to the third power keeps its order while roughly tripling its weight, shifting AUROC by 1.66 points on average. Eq.~(\ref{eq-pred}) predicts the sign in 58 of 60 cases and the new AUROC with 0.39 points MAE (equal weights: 1.68).

\begin{table}[t]
\centering
\caption{The formula on medical images. Mean absolute error of the predicted AUROC in points, for 20 products per benchmark and for 20 products in which one of two scores is raised to the third power. \emph{Change} is the mean absolute change of the AUROC under this power.}
\label{tab-medical}
\small
\setlength{\tabcolsep}{4pt}
\begin{tabular}{@{}lccccc@{}}
\toprule
& \multicolumn{2}{c}{Products} & \multicolumn{3}{c}{One score cubed} \\
\cmidrule(lr){2-3}\cmidrule(l){4-6}
Benchmark & $c_j$ & Equal & Change & $c_j$ & Equal \\
\midrule
Brain MRI & 0.80 & 0.88 & 2.13 & 0.76 & 2.16 \\
Liver CT & 0.24 & 0.48 & 2.15 & 0.27 & 2.15 \\
Retinal OCT & 0.19 & 0.28 & 0.69 & 0.15 & 0.73 \\
\midrule
Mean & 0.41 & 0.55 & 1.66 & 0.39 & 1.68 \\
\bottomrule
\end{tabular}
\end{table}

\paragraph{Tabular data.}
Eq.~(\ref{eq-pred}) makes no image-specific assumptions. Across the 47 tabular datasets of ADBench \citep{han2022adbench} with five classical detectors (5-NN, LOF \citep{breunig2000lof}, isolation forest \citep{liu2008isolation}, Mahalanobis \citep{ledoit2004well}, and PCA residual; run in scikit-learn \citep{pedregosa2011scikit}, Appendix~\ref{app-tabular}), it predicts 920 products with 0.66 points MAE versus 1.99 for equal weights. These scores vary far more than image scores, exposing the first-order boundary: MAE is 0.44 when every $c_j \le 0.5$ (0.42 with $q_j$) and 0.94 when some $c_j > 1$ (0.64 with $q_j$; 0.54 overall versus 0.21 on industrial images). When one score in each of the 924 ordered tabular pairs was cubed, MAE was 1.03 points with $c_j$ and 0.43 with $q_j$. Cubing shifted AUROC by 1.49 points on average in absolute terms, and Eq.~(\ref{eq-pred}) with $q_j$ estimated those shifts with 0.28 points MAE.

\subsection{A Better Default without Labels}

\begin{table*}[t]
\centering
\caption{Fusion rules that use clean references only. Image AUROC, AP and F1 (\%) as the mean over all pairs and triples of a benchmark, with views as the unit on Real-IAD.}
\label{tab-rules}
\footnotesize
\setlength{\tabcolsep}{6pt}
\begin{tabular}{@{}l*{9}{c}@{}}
\toprule
& \multicolumn{3}{c}{MVTec AD} & \multicolumn{3}{c}{VisA} & \multicolumn{3}{c}{Real-IAD} \\
\cmidrule(lr){2-4}\cmidrule(lr){5-7}\cmidrule(lr){8-10}
Rule & AUROC & AP & F1 & AUROC & AP & F1 & AUROC & AP & F1 \\
\midrule
Product & 98.03 & 99.30 & 97.79 & 94.14 & 94.15 & 91.04 & 90.52 & 87.92 & 81.19 \\
\midrule
Sum of z-scores & 98.27 & 99.36 & 97.87 & \textbf{95.10} & \textbf{95.02} & \textbf{91.94} & 91.51 & 88.88 & 82.32 \\
Sum of robust z-scores & 98.28 & \textbf{99.37} & \textbf{97.93} & 95.09 & 94.98 & 91.86 & \textbf{91.55} & \textbf{88.91} & \textbf{82.38} \\
Sum after min-max scaling & 98.24 & 99.35 & 97.85 & 95.04 & 94.96 & 91.90 & 91.47 & 88.87 & 82.25 \\
Sum of reference ranks & 98.11 & 99.29 & 97.69 & 95.06 & 94.94 & 91.90 & 91.37 & 88.56 & 82.13 \\
Largest z-score & \textbf{98.33} & 99.35 & 97.83 & 94.75 & 94.92 & 91.40 & 91.10 & 88.17 & 81.97 \\
Decorrelated sum & 98.22 & 99.34 & 97.87 & 94.82 & 94.76 & 91.58 & 91.35 & 88.74 & 82.13 \\
\bottomrule
\end{tabular}
\end{table*}

The sum of Eq.~(\ref{eq-zsum}) has a higher mean AUROC than the product in all six rows of Table~\ref{tab-sum}, and every interval excludes zero.
Its advantage is largest in the worst case, as Proposition~\ref{prop-equal} suggests. The product falls up to 4.7 points below the best detector of a combination and the sum at most 2.0 points.
On MVTec AD and Real-IAD the sum even exceeds the best single detector on average, which could only be identified with labels.
Given individual AUROCs and within-class correlations, Eq.~(\ref{eq-pred}) identifies the better rule in 58 of 60 cases, versus 49 for always choosing the sum.
Across the 30 industrial pairs, replacing the product with a standardized sum changed AUROC by 0.76 points on average in absolute terms. Eq.~(\ref{eq-pred}) estimated these changes with 0.13 points MAE (0.04 on MVTec AD, 0.08 on VisA, 0.27 on Real-IAD), matching the direction on all 22 pairs with shifts of at least 0.10 points. On the 920 tabular products, shifts averaged 1.87 points and Eq.~(\ref{eq-pred}) estimated them with 0.59 points MAE.

Table~\ref{tab-rules} compares the plain sum against five reference-only rules (Appendix~\ref{app-pairs}); it beats the product on every benchmark and stays within 0.1 points of the best rule. Proposition~\ref{prop-equal}'s equicorrelation holds identically for pairs; across triples, the median correlation spread is 0.14--0.18 (from Appendix Table~\ref{tab-app-pairs}), and decorrelating trails equal weights.

\subsection{Better Weights from a Few Defects}

\begin{table}[t]
\centering
\caption{Weights from $k$ labeled defects per category. AUROC (\%) as means over the triples of a benchmark and ten draws. The sum of z-scores uses no labels. \emph{Best detector} is the one with the highest AUROC on the drawn defects. The drawn defects are left out of the evaluation, so the sum changes slightly with $k$.}
\label{tab-few}
\small
\setlength{\tabcolsep}{6pt}
\begin{tabular}{@{}lcccc@{}}
\toprule
& $k=2$ & $k=5$ & $k=10$ & $k=20$ \\
\midrule
\multicolumn{5}{@{}l}{\emph{MVTec AD}} \\
Sum of z-scores & \textbf{98.41} & 98.39 & 98.38 & 98.42 \\
Eq.~(\ref{eq-opt}) & 98.36 & \textbf{98.50} & \textbf{98.55} & \textbf{98.64} \\
Logistic regression & 98.03 & 98.25 & 98.47 & 98.59 \\
Best detector & 98.05 & 98.16 & 98.19 & 98.41 \\
\midrule
\multicolumn{5}{@{}l}{\emph{VisA}} \\
Sum of z-scores & 95.43 & 95.36 & 95.42 & 95.42 \\
Eq.~(\ref{eq-opt}) & \textbf{95.77} & \textbf{96.01} & \textbf{96.23} & \textbf{96.28} \\
Logistic regression & 93.56 & 95.35 & 96.00 & 96.21 \\
Best detector & 95.22 & 95.56 & 95.80 & 95.87 \\
\midrule
\multicolumn{5}{@{}l}{\emph{Real-IAD views}} \\
Sum of z-scores & \textbf{91.81} & \textbf{91.82} & 91.81 & 91.82 \\
Eq.~(\ref{eq-opt}) & 91.44 & 91.63 & \textbf{91.90} & \textbf{92.01} \\
Logistic regression & 87.48 & 89.60 & 91.05 & 91.59 \\
Best detector & 90.43 & 90.70 & 91.16 & 91.30 \\
\bottomrule
\end{tabular}
\end{table}

Some lines have a handful of known defects. Eq.~(\ref{eq-pred}) then turns from an explanation into a design tool. We take the nonnegative weights that maximize it,
\begin{equation}
\label{eq-opt}
c^{*} \in \arg\max_{c\,\ge\,0}\; \frac{c^{\top} d}{\sqrt{c^{\top}\! R_0\, c}}.
\end{equation}
Here $R_0$ is the correlation of the scores on clean references, and $d_j$ follows from the AUROC of the $k$ defects against the references. The weights act on z-scores.
If no entry of $R_0^{-1}d$ is negative, $c^{*}$ is proportional to it. Otherwise some scores receive no weight and the weights of the others change as well. A small nonnegative least squares problem gives the exact solution (Appendix~\ref{app-pairs}).
We drew the defects from the test set and excluded them when evaluating every rule.

With ten defects the weights improve on the sum on average on every benchmark (Table~\ref{tab-few}). The gain is 0.17 points on MVTec AD [$-$0.01, 0.40], 0.81 on VisA [0.20, 1.54] and 0.09 on Real-IAD [$-$0.10, 0.26].
Logistic regression on the same scores needs more labels, since it has to learn from the defects what the formula takes from the references.
Trusting the detector that looks best on the defects is worse than the formula at every $k$.

\paragraph{A new category without labels.}
A line often adds a category of which no defect has been seen yet. The separations can then come from the categories that have labels. We leave out one category at a time and take $d$ as the mean over the other categories. Everything else comes from the clean references of the new one.
Over all pairs and triples these weights improve on the sum by 0.07 points on MVTec AD [$-$0.04, 0.20], 0.69 on VisA [0.20, 1.31] and 0.31 on Real-IAD [0.17, 0.46]. Separations from the other benchmark still add 0.14 points on MVTec AD [$-$0.09, 0.41] and 0.37 on VisA [0.10, 0.69] (Appendix~\ref{app-new}).

\section{Products inside Published Detectors}
\label{sec-stfpm}

\begin{table}[t]
\centering
\caption{The product inside PatchCore. AUROC (\%) of the patch distance $s^*$, of the factor $w$, and of the product as measured and as predicted by Eq.~(\ref{eq-pred}). $c_w/c_s$ is the weight of $w$ relative to $s^*$.}
\label{tab-patchcore}
\footnotesize
\setlength{\tabcolsep}{3.6pt}
\begin{tabular}{@{}llccccc@{}}
\toprule
Encoder & Data & $s^*$ & $w$ & $w\,s^*$ & Predicted & $c_w/c_s$ \\
\midrule
WRN50 & MVTec AD & 98.58 & 36.09 & 98.47 & 98.21 & 0.19 \\
WRN50 & VisA & 91.61 & 44.35 & 91.32 & 91.14 & 0.16 \\
DINOv3 & MVTec AD & 99.17 & 27.17 & 99.09 & 99.04 & 0.14 \\
DINOv3 & VisA & 98.12 & 40.66 & 98.08 & 98.05 & 0.11 \\
\bottomrule
\end{tabular}
\end{table}

\paragraph{PatchCore.}
The image score of PatchCore is $w\,s^*$, where $s^*$ is the largest patch distance and
\begin{equation}
w = 1 - \frac{\exp d(p^*, m^*)}{\sum_{m \in \mathcal{N}_9(m^*)} \exp d(p^*, m)}
\label{eq-weight}
\end{equation}
compares the distance to the matched memory patch $m^*$ with the distances to its nine neighbors in the memory. It should raise the score when the match is rare among normal patches.
We compute both factors with the published WideResNet-50 features and with DINOv3 (Table~\ref{tab-patchcore}).

The formula shows what the re-weighting does. By itself $w$ ranks images worse than chance. A defect patch is far from all nine neighbors alike, which moves $w$ toward its lower limit of $8/9$.
The product survives because $w$ hardly varies. Its weight is 11--19\% of $s^*$, and Eq.~(\ref{eq-pred}) predicts the loss within 0.3 points (Figure~\ref{fig:key}a,b).

The weight can be turned up without touching the order. In $w^g s^*$ the weight of $w$ in Eq.~(\ref{eq-loglin}) grows by the factor $g$. At $g=4$ the product loses at most 1.5 points against the published one, and at $g=16$ it loses 6.9 to 11.8 points (Figure~\ref{fig:key}c). The formula gives this direction but overstates the loss at large $g$, because the distances of defective images spread more than those of normal images (Appendix~\ref{app-products}).
A sum of z-scores, which gives $w$ full weight, is also worse than $s^*$, by 1.0 to 3.7 points; in PatchCore, dropping $w$ beats both the product and the equal-weight sum. In general, however, Eq.~(\ref{eq-pred}) shows that even a below-chance factor can raise AUROC through negative correlation (for $d=(1,-0.1)$ and correlation $-0.5$, weights $(1,0.5)$ lift AUROC from 76.02\% to 78.10\%), so standalone AUROC alone cannot dictate removal.

\paragraph{STFPM.}
STFPM trains a student network on normal images and multiplies the discrepancy maps of three layers.
We train it with its published settings and anchor one layer at a time for image AUROC and pixel AP.
The sign of the mean change agrees with the quality gap in 11 of 12 cases, where always expecting harm gives 9. Over the 81 layer-category pairs, the rank correlation is 0.77 for image AUROC and 0.86 for pixel AP (Appendix~\ref{app-products}).
Changes stay within 1.03 points because layer maps have little offset.

\section{Tail-Aware Reference Anchoring}
\label{sec-method}

\begin{figure*}[t]
\centering
\includegraphics[width=0.72\textwidth]{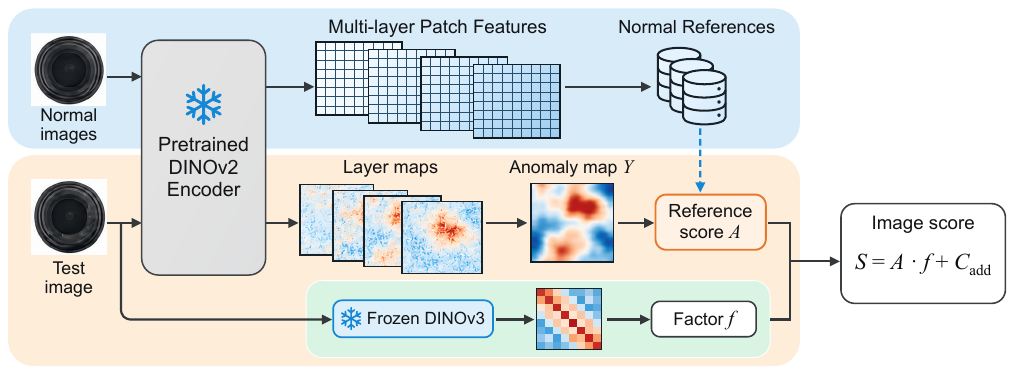}
\caption{TARA inference pipeline ($S = A \cdot f + C_{\mathrm{add}}$). A frozen DINOv2 encoder builds a normal reference bank from multi-layer patch features and scores layer maps at test time; their geometric mean is tail-stretched into $Y$. Reference normalization combines the top mean of $Y$ and local excess into $A$, which is multiplied by a frozen DINOv3 factor $f$ (Appendix~\ref{app-algo}). Images and maps are illustrative.}
\label{fig:tara-pipeline}
\end{figure*}

Sections~\ref{sec-test} and~\ref{sec-stfpm} showed how normal baselines govern implicit weights across external detector products and inside PatchCore and STFPM. We now detail Tail-Aware Reference Anchoring (TARA) and use rank-preserving controls to isolate how reference anchoring preserves primary map influence while suppressing multi-view false alarms.

\subsection{The Detector and Its Controls}
\label{sec-controls}

TARA uses two frozen encoders (Figure~\ref{fig:tara-pipeline}). It returns an anomaly map $Y$ and an image score
\begin{equation}
\label{eq-final}
S = A f + C_{\mathrm{add}} .
\end{equation}
We amplify differences among the largest values in an 896-pixel DINOv2 map $Y$ and let $T$ be its top-1\% mean. Our primary score (the \emph{body} $A$) compares $T$ and local excess over normal maxima against clean references, vanishing if neither exceeds any reference. Unlike symmetric peer detectors (Section~\ref{sec-test}), DINOv3 factor $f$ checks multi-patch support to scale $A>0$ while keeping $A=0$ at zero, and $C_{\mathrm{add}}$ flags missing parts or color shifts (Appendices~\ref{app-algo}--\ref{app-calc},~\ref{app-overall}; ProCon, \citealp{chae2026procon}, in Table~\ref{tab-primary}).

On the U blocks in Figure~\ref{fig:same}a ($C_{\mathrm{add}}=0$), the chipped-to-intact ratio is $1.30$ under $T$ and $5.72$ under $A$, whereas $f$ favors the intact block by $2.15$. Adding the category offset below ($0.735$) to $A$ lowers its ratio to $1.93$ and inverts the product, matching the top mean.

We replace $A$ by $T/\max_k T_k$ (over clean references $k$) with $Y$, $f$, and $C_{\mathrm{add}}$ fixed, and test three rank-versus-range controls:
\begin{itemize}
\item \textbf{Range-matched.} Order of $T$ with sorted values of $A$ per category ($A=0$ can tie low scores; diagnostic).
\item \textbf{Zero-shifted.} $\max(T-\operatorname{med}_k T_k,\,0)/\max_k T_k$, from clean references (may tie below median).
\item \textbf{Offset body.} $A+\operatorname{med}_k T_k/\max_k T_k$, preserving the exact ranking of $A$ with no new ties.
\end{itemize}

We evaluate MVTec AD, VisA, Real-IAD (30 categories, 114,585 views), and KolektorSDD2 (KSDD2, \citealp{bozic2021mixed}) under one rule.
MVTec AD and VisA were inspected while developing TARA; 29 of 30 Real-IAD categories (pilot category audiojack; Appendix~\ref{app-lineage}) and KSDD2 serve as held-out evaluations.
We use seed 0 and 95\% percentile intervals from 10,000 paired bootstrap resamples stratified by category and label (resampling whole items on Real-IAD), reporting both single-view and five-view-maximum item AUROC.

\subsection{Keeping the Ranking and Changing the Values}
\label{sec-range}

\begin{table}[t]
\centering
\caption{Image AUROC (\%) when only the body of Eq.~(\ref{eq-final}) changes (top), and for unfused scores (bottom). \emph{Item} is Real-IAD item AUROC under the maximum over five views. Two rows use standard normalizations of $T$ by the references, \emph{z-score} (clipped at zero) and \emph{quantile} (the share of references below $T$).}
\label{tab-range}
\small
\setlength{\tabcolsep}{2.6pt}
\begin{tabular}{lrrrrr}
\toprule
 & MVTec & VisA & \multicolumn{2}{c}{Real-IAD} & KSDD2 \\
\cmidrule(lr){4-5}
Body & & & View & Item & \\
\midrule
$A$ (TARA) & 100.000 & 99.020 & 91.456 & 97.546 & 95.432 \\
$T/\max T_k$ & 99.553 & 96.254 & 87.398 & 96.847 & 95.812 \\
\quad range-matched & 99.921 & 98.920 & 91.875 & 97.348 & 95.289 \\
\quad zero-shifted & 99.464 & 98.698 & 91.461 & 97.210 & 95.317 \\
\quad z-score & 99.860 & 99.049 & 91.712 & 97.218 & 95.190 \\
\quad quantile & 99.809 & 98.391 & 88.314 & 97.015 & 95.443 \\
$A$ + offset & 99.936 & 96.828 & 89.133 & 97.378 & 96.093 \\
\midrule
$A$ alone & 99.897 & 99.129 & 92.495 & 96.989 & 95.198 \\
$T$ alone & 99.792 & 98.945 & 92.773 & 96.283 & 95.049 \\
$f$ alone & 99.318 & 95.327 & 85.046 & --- & 95.239 \\
\bottomrule
\end{tabular}
\end{table}

\begin{figure}[t]
\centering
\includegraphics[width=0.77\linewidth]{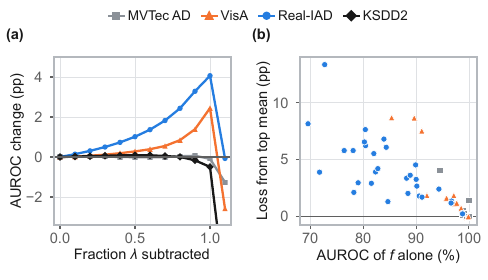}
\caption{An offset in the body transfers ranking to the auxiliary factor. (a) Image AUROC when a fraction $\lambda$ of the median clean-reference score is subtracted from $T$, relative to $\lambda=0$. Above $\lambda=1$, many defective images are clipped to zero. (b) Loss from the top mean in each of the 57 categories of the three multi-category benchmarks against the AUROC of the factor $f$ alone.}
\label{fig:offset}
\end{figure}

\paragraph{Does the reference score rank images better?}
By view AUROC, $A$ and $T$ each lead in 15 of 30 Real-IAD categories alone. Multiplying both by $f$ gives $A$ the lead in all 30, with or without $C_{\mathrm{add}}$ (Figure~\ref{fig:offset}b shows the full detector). Replacing $A$ with $T/\max_k T_k$ lowers AUROC by 4.058 points on Real-IAD ($[3.931, 4.184]$; 4.136 over the 29 held-out categories), 2.766 on VisA ($[2.024, 3.569]$), and 0.447 on MVTec AD ($[0.164, 0.803]$). No other component has a comparable effect (Appendix~\ref{app-controls}).

\paragraph{What if we keep the order given by the top mean?}
Without fusion, $A$ and $T$ are close (Table~\ref{tab-range}): $A$ leads by 0.105 points on MVTec AD and 0.185 on VisA, and trails by 0.278 on Real-IAD ($[0.232, 0.324]$). Assigning $A$'s values to $T$'s ranks lifts Real-IAD from 87.398\% to 91.875\% ($+0.419$ over TARA, $[0.387, 0.453]$), leaving 0.079 and 0.100 losses on MVTec AD and VisA (Figure~\ref{fig:same}b).

\paragraph{Can normal images alone explain the loss?}
On normal images $T/\max_k T_k$ has median 0.84 on MVTec AD and 0.76 on VisA and Real-IAD, leaving $f$ with 87\%, 86\%, and 94\% of the first-order weight (estimated on normal test images). Subtracting the reference median and clipping at zero restores Real-IAD view AUROC to 91.461\% (TARA: 91.456\%) and recovers 88\% of the VisA loss; on MVTec AD it costs 0.09 points, while a clipped z-score recovers 69\%.

Clipping can create ties, so to preserve every pairwise order of $A$ we instead add the normalized median to $A$ (Proposition~\ref{prop-offset}). With $Y$, $f$, and $C_{\mathrm{add}}$ fixed, AUROC drops by 2.323 points on Real-IAD views and 2.192 on VisA.

AUROC on VisA and Real-IAD rises as the offset is removed and drops past the typical normal score (Figure~\ref{fig:offset}a).
Categories where $f$ is weakest lose the most (Figure~\ref{fig:offset}b; Spearman $-0.71$ to $-0.95$).
On KSDD2, where $f$ slightly beats $A$, adding the offset raises AUROC by 0.661 points ($[0.013, 1.457]$), as predicted.

\paragraph{When is the second signal useful?}
On Real-IAD, $T$ alone leads on single views but ranks last on whole items (Table~\ref{tab-range}). The second encoder suppresses false peaks on normal views, helping TARA rank first under the five-view maximum (Appendix~\ref{app-views}).

\begin{table}[t]
\centering
\caption{View AUROC (\%) on Real-IAD for five detectors alone and multiplied by the DINOv3 multiplier $B$ inside $f$, before and after subtracting the median clean-reference score. \emph{Med.} is that median divided by the reference maximum. $B$ alone reaches 85.09\%. Brackets give 95\% bootstrap intervals over items.}
\label{tab-other}
\footnotesize
\setlength{\tabcolsep}{1.8pt}
\begin{tabular}{@{}lcccccl@{}}
\toprule
& & & \multicolumn{2}{c}{Fused with $B$} & \multicolumn{2}{c@{}}{} \\
\cmidrule(lr){4-5}
Detector & Med. & Alone & Raw & Shifted & \multicolumn{2}{c@{}}{Change} \\
\midrule
ProCon & 0.79 & 91.80 & 87.66 & 91.34 & $+3.68$ & {\scriptsize[3.54, 3.82]} \\
ProCon 896 & 0.77 & 91.62 & 88.14 & 91.41 & $+3.27$ & {\scriptsize[3.12, 3.42]} \\
PatchCore & 0.68 & 89.65 & 88.92 & 89.67 & $+0.74$ & {\scriptsize[0.56, 0.93]} \\
CLIP & 0.52 & 82.87 & 88.57 & 84.64 & $-3.93$ & {\scriptsize[$-$4.12, $-$3.74]} \\
AnomalyDINO & 0.36 & 89.95 & 90.09 & 90.20 & $+0.11$ & {\scriptsize[0.02, 0.20]} \\
\bottomrule
\end{tabular}
\end{table}

\paragraph{When does subtracting the median hurt?}
Combining five detectors with DINOv3 multiplier $B$ from $f$ (Table~\ref{tab-other}), subtracting the reference median lifts the four detectors stronger than $B$ by 0.11 to 3.68 points (ProCon $+3.68$) but costs weaker CLIP 3.93 points: higher weight helps or hurts according to score quality. On five-view items, where $B$ suppresses normal-view false peaks, this shift lowers item AUROC on three of five detectors (Appendix~\ref{app-controls}).

\section{Discussion}
\label{sec-discussion}

\paragraph{Choosing weights.}
Normal references expose implicit weights and yield equal standardized weights, beating raw products in 49 of 60 industrial combinations. With factor AUROCs and class correlations, Eq.~(\ref{eq-pred}) selects the better rule in 58 cases; with a few defects, Eq.~(\ref{eq-opt}) refines them.

\paragraph{Limits of the approximation.}
Positive powers preserve a factor's ranking, yet their product AUROC is harder to estimate: at $g=16$ on MVTec AD (WideResNet-50), Eq.~(\ref{eq-pred}) predicts 66.87\% for PatchCore versus 86.67\% measured, as defect distances vary more than normal ones (Appendix~\ref{app-products}). Proposition~\ref{prop-offset} still holds at zero.

\section{Conclusion}

Replacing a score in a product changes its ranking and weight. Normal variation ($\sigma/m$ to first order) quantifies that weight without labels, predicts product AUROC from factor AUROCs and correlations, and motivates standardized sums when quality is unknown. TARA anchors tail-stretched maps before cross-encoder verification, leading our seven-metric comparisons. Fixing ranks while shifting or matching values isolates reweighting.

\clearpage
\section*{Impact Statement}
Reference scoring changes which items receive attention even when the highlighted pixels stay fixed. A shifted or contaminated reference bank may raise the number of missed defects. Item-level validation is necessary when a single image is only one view of an item.

\section*{AI Disclosure Statement}
Generative AI tools assisted with research planning, implementation, and analysis in the underlying project. They also helped draft this manuscript, prepare figures, and check reported comparisons. The authors retain responsibility for the claims, references, and interpretation.

\bibliography{references}
\bibliographystyle{icml2027}

\clearpage
\appendix
\onecolumn
\raggedbottom
\section*{\Large Appendix}
\noindent\textbf{Contents.}
\ref{app-algo}~The TARA Score;\;
\ref{app-calc}~Computation and Boundary Cases;\;
\ref{app-lineage}~Components and Variants of TARA;\;
\ref{app-num}~Evaluation Details;\;
\ref{app-pairs}~Products of Two Detectors;\;
\ref{app-new}~A New Category without Labels;\;
\ref{app-medical}~Medical Images;\;
\ref{app-tabular}~Tabular Data;\;
\ref{app-products}~Settings of the Published Products;\;
\ref{app-views}~View and Item Rankings on Real-IAD;\;
\ref{app-maps}~Maps of Individual Images;\;
\ref{app-overall}~Overall Detection and Localization.
\medskip

\section{The TARA Score}
\label{app-algo}

TARA maps an image to a $256\times256$ anomaly map $Y$ and a scalar score $S$. No weights are trained on the target data, and no test statistics enter inference. When a training image is scored as a reference, it is excluded from its own comparison.

\begin{table}[H]
\centering
\caption{Full system comparison between the five-bank reference detector F and TARA at seed 0 (\%). \emph{Item} is whole-item AUROC on Real-IAD (maximum over five views). MVTec AD and VisA were inspected during development.}
\label{tab-primary}
\small
\setlength{\tabcolsep}{6pt}
\begin{tabular}{@{}ll*{8}{c}@{}}
\toprule
 & & \multicolumn{3}{c}{Image} & \multicolumn{4}{c}{Pixel} & \\
\cmidrule(lr){3-5}\cmidrule(lr){6-9}
Data & Rule & AUROC & AP & F1 & AUROC & AP & F1 & AUPRO & Item \\
\midrule
MVTec AD & F & 99.68 & 99.88 & 99.17 & 98.25 & 75.24 & 72.00 & 95.19 & --- \\
 & TARA & \textbf{100.00} & \textbf{100.00} & \textbf{100.00} & \textbf{98.52} & \textbf{81.03} & \textbf{75.82} & \textbf{96.43} & --- \\
\midrule
VisA & F & 98.49 & 98.59 & 96.25 & 98.87 & 56.95 & 58.40 & 94.00 & --- \\
 & TARA & \textbf{99.02} & \textbf{99.17} & \textbf{96.74} & \textbf{99.10} & \textbf{66.20} & \textbf{64.87} & \textbf{96.43} & --- \\
\midrule
Real-IAD & F & \textbf{91.78} & \textbf{89.02} & 82.89 & \textbf{98.89} & 51.73 & 53.33 & 95.03 & 95.81 \\
 & TARA & 91.46 & 86.42 & \textbf{83.47} & \textbf{98.89} & \textbf{65.67} & \textbf{64.03} & \textbf{96.90} & \textbf{97.55} \\
\midrule
KSDD2 & F & 93.99 & 86.43 & 81.63 & 97.72 & 74.45 & 68.56 & 85.90 & --- \\
 & TARA & \textbf{95.43} & \textbf{89.80} & \textbf{84.31} & \textbf{98.02} & \textbf{76.97} & \textbf{70.49} & \textbf{88.89} & --- \\
\bottomrule
\end{tabular}
\end{table}

\subsection{Map and Reference-Normalized Body}

Frozen DINOv2 features from four layers, computed at 896-pixel resolution over four translated windows, are matched to the clean bank, and the geometric mean of the four layer maps is the base map $G$.
Let $X$ and $Z$ be independent uniform draws from the $K=655$ largest values of $G$, about 1\% of its pixels.
The lifted map stretches the upper tail,
\begin{equation}
\label{eq-lift}
Y(g) = g + \mathbb{E}\bigl[\max(g - Z, 0)\bigr].
\end{equation}
This function is strictly increasing, so it changes no pixel ranking within an image.
The lifted top mean summarizes the map,
\begin{equation}
\label{eq-topmean}
T = \mathbb{E}[Y(X)] = \mathbb{E}\bigl[\max(X, Z)\bigr].
\end{equation}

The body compares the query with normal variation. Let $U$ be the excess length of $G$ above the normal maximum at the same location (Eq.~(\ref{eq-excess})), and let $(U_i,T_i)$ be the values for clean references $i=1,\dots,N$.
From the standardized differences $x_i$ and $y_i$ of $(U,T)$ to reference $i$, define $m_i=\max(0,x_i,y_i)$, $a_i=\max(x_i,0)$ and $b_i=\max(-y_i,0)$. Then
\begin{equation}
\label{eq-indep}
\tilde{A} = \frac{1}{N^2} \sum_{i=1}^{N} \sum_{j=1}^{N} \sqrt{m_i^2 + a_i b_j},
\qquad
A = \frac{\tilde{A}}{\max_k \tilde{A}_k},
\end{equation}
where $\tilde{A}_k$ is the same quantity for reference $k$ with $k$ left out.
A query that exceeds no reference on either axis has $A=0$. The body therefore has a natural zero.

\subsection{Auxiliary Factors}

A separate DINOv3 pass at $512\times512$ gives a multiplier $B$ that asks whether the evidence survives without its strongest token.
On the $32 \times 32$ DINOv3 token grid, let $\mu_t$ be the probability that the location attaining $\max(X, Z)$ in Eq.~(\ref{eq-topmean}) falls in token $t$, with tied values sharing mass equally so that $\sum_t \mu_t = 1$.
Let $e_t$ be the energy of token $t$ in Eq.~(\ref{eq-energy}), which combines DINOv3 distances with the agreement of the four DINOv2 layers, and set $p_t = e_t / \sum_k e_k$.
The leave-one-token-out multiplier is
\begin{equation}
\label{eq-dinov3-b}
B = \left( \sum_t p_t \frac{\sum_k e_k - e_t}{1 - \mu_t} \right)^{1/4},
\end{equation}
with $B = 0$ if $\sum_k e_k = 0$ or $1 - \mu_t = 0$.
Equivalently, $B^4$ is the expected energy-to-mass ratio of the remaining tokens when token $t$ is removed with probability $p_t$.
If $e_t = c\,\mu_t$ for every token, then $B^4 = c$.
Raising a single token $e_s$ with the other tokens fixed keeps $B^4 \le \sum_{t \ne s} e_t [(1 - \mu_s)^{-1} + (1 - \mu_t)^{-1}]$, so one isolated token cannot lift $B$ past a limit set by the remaining tokens.
Two votes choose how $B$ is used,
\begin{equation}
\label{eq-votes}
\begin{aligned}
V_1 &= \mathbf{1}\!\left\{ \textstyle\sum_{i} \mathbf{1}\{U > U_i,\; T > T_i\} > N/2 \right\}, \\
V_2 &= \mathbf{1}\{B > 1\}.
\end{aligned}
\end{equation}
The final score is the body times a factor $f$ plus small additive terms for absent parts and unusual color (Appendix~\ref{app-terms}),
\begin{equation}
\label{eq-app-final}
S = A f + C_{\mathrm{add}},
\quad
f = \begin{cases}
B^2 & V_1 = 1,\ V_2 = 1, \\
\max(u, v)\, B & V_1 = 1,\ V_2 = 0, \\
B & V_1 = 0.
\end{cases}
\end{equation}
Here $u\in(0,1]$ and $v\in[0,1]$ are a spatial and an optical penalty, defined at Eq.~(\ref{eq-radius}) and below it.
Neither $f$ nor $C_{\mathrm{add}}$ depends on $A$. We can therefore exchange the body and leave everything else untouched.

\subsection{Matched Controls}
\label{app-controls}

\begin{figure*}[t]
\centering
\includegraphics[width=\textwidth]{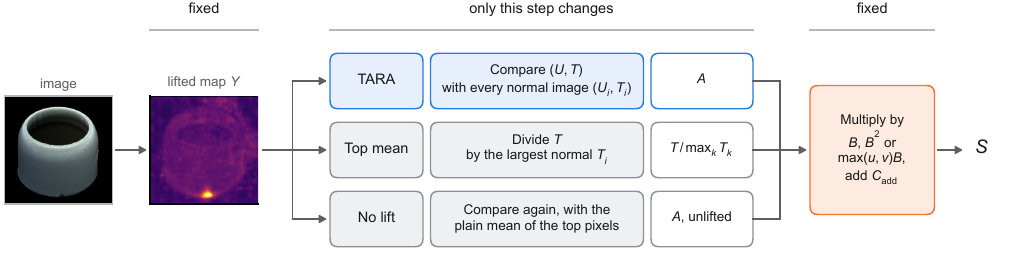}
\caption{The two primary controls change one step of the image readout. The lifted map $Y$, the first vote $V_1$ and the downstream factors stay the same in all three rows. \emph{Top mean} (I6) replaces the normal-reference body $A$ with $T/\max_k T_k$. \emph{No lift} (I7) keeps the reference comparison but computes it from the unlifted top-655 means of the query and of every normal image.}
\label{fig:mechanism}
\end{figure*}

All controls share $Y$, so their pixel metrics are identical. Seven controls remove one component each.
\begin{itemize}
\item \textbf{I1} removes the penalty, $\max(u,v)=1$.
\item \textbf{I2} sets the multiplier $B$ to 1 but keeps $V_2$.
\item \textbf{I3} removes the votes and uses $S=AB+C_{\mathrm{add}}$.
\item \textbf{I4} removes every DINOv3 factor, $S=A+C_{\mathrm{add}}$.
\item \textbf{I5} removes the additive terms, $C_{\mathrm{add}}=0$.
\item \textbf{I6} replaces the body $A$ by $T/\max_k T_k$.
\item \textbf{I7} keeps the body but computes it from the unlifted top mean $\mathbb{E}[X]$ for the query and all references.
\end{itemize}
I6 is the exchange studied in Section~\ref{sec-range}. I7 tests the tail lift inside the body. Figure~\ref{fig:mechanism} compares both with TARA.

\begin{table}[H]
\centering
\caption{Single-component ablations on the fixed map $Y$ at seed 0. Entries are macro image AUROC (\%) after the removal (view AUROC on Real-IAD). Brackets give 95\% bootstrap intervals of the change (in points) relative to the full score. Removing I1 changes no score on KSDD2, so it is excluded there.}
\label{tab-ablation}
\small
\setlength{\tabcolsep}{6pt}
\begin{tabular}{lllll}
\toprule
Removed component & MVTec AD & VisA & Real-IAD & KSDD2 \\
\midrule
None (full TARA) & 100.00 & 99.02 & 91.46 & 95.43 \\
\midrule
I1 Penalty & 100.00 {\scriptsize[$-$0.011, 0.000]} & 99.19 {\scriptsize[0.026, 0.318]} & 91.54 {\scriptsize[0.058, 0.104]} & excluded \\
I2 Multiplier & 99.95 {\scriptsize[$-$0.115, $-$0.009]} & 98.72 {\scriptsize[$-$0.482, $-$0.142]} & 92.31 {\scriptsize[0.773, 0.930]} & 95.18 {\scriptsize[$-$0.482, $-$0.072]} \\
I3 Votes & 99.99 {\scriptsize[$-$0.029, 0.000]} & 99.13 {\scriptsize[$-$0.036, 0.271]} & 92.15 {\scriptsize[0.654, 0.735]} & 95.42 {\scriptsize[$-$0.049, 0.016]} \\
I4 DINOv3 path & 99.94 {\scriptsize[$-$0.125, $-$0.014]} & 98.92 {\scriptsize[$-$0.329, 0.122]} & 92.36 {\scriptsize[0.819, 0.986]} & 95.18 {\scriptsize[$-$0.482, $-$0.072]} \\
I5 Additive terms & 99.97 {\scriptsize[$-$0.080, 0.000]} & 99.12 {\scriptsize[$-$0.078, 0.337]} & 91.31 {\scriptsize[$-$0.188, $-$0.100]} & 95.45 {\scriptsize[0.000, 0.043]} \\
\textbf{I6 Reference body} & 99.55 {\scriptsize[$-$0.803, $-$0.164]} & 96.25 {\scriptsize[$-$3.569, $-$2.024]} & 87.40 {\scriptsize[$-$4.184, $-$3.931]} & 95.81 {\scriptsize[$-$0.551, 1.382]} \\
I7 Tail lift in body & 99.99 {\scriptsize[$-$0.033, 0.000]} & 98.87 {\scriptsize[$-$0.225, $-$0.078]} & 91.07 {\scriptsize[$-$0.402, $-$0.371]} & 95.26 {\scriptsize[$-$0.303, $-$0.064]} \\
\bottomrule
\end{tabular}
\end{table}

Table~\ref{tab-ablation} removes one component at a time. Exchanging the reference body (I6) causes the largest loss on the three multi-category benchmarks. The tail lift inside the body (I7) helps on VisA, on KSDD2 and in 28 of 30 Real-IAD categories. The votes and the penalty do not transfer. Both hurt Real-IAD, and neither is needed on any benchmark. Without the DINOv3 path (I4) view AUROC on Real-IAD rises by 0.903 points.

\subsection{The Five Detectors with the DINOv3 Multiplier}

Table~\ref{tab-other} multiplies each detector by $B$. The raw fusion uses $s/\max_k s_k$ and the shifted fusion $\max(s-\operatorname{med}_k s_k,0)/\max_k s_k$. Before this run we expected that anchoring would help all five detectors. It helps four, and CLIP agrees with Section~\ref{sec-offset} and not with our expectation. The zero shift lowers the item AUROC of three of the five.
The gains are largest for the two detectors whose median reference score is closest to the maximum.

\section{Computation and Boundary Cases}
\label{app-calc}

This section documents the deterministic computation of TARA and its boundary conditions.

\subsection{Deterministic Computation of $Y$ and $T$}

Given a $256 \times 256$ base anomaly map $G$ ($65{,}536$ pixels), let $g_{(1)} \ge g_{(2)} \ge \dots \ge g_{(K)}$ be the $K = 655$ largest pixel values sorted in descending order.
For any pixel value $g$ in $G$, the expectation in Eq.~(\ref{eq-lift}) is computed exactly without sampling noise as
\begin{equation}
\label{eq-app-lift}
Y(g) = g + \frac{1}{K} \sum_{m=1}^{K} \max\bigl(g - g_{(m)}, 0\bigr).
\end{equation}
If $g \le g_{(K)}$, every term in the sum is zero and $Y(g) = g$.
For $g = g_{(r)}$ with $1 \le r \le K$, the sum reduces to $(K - r) g_{(r)} - \sum_{m=r+1}^{K} g_{(m)}$, which is evaluated in $O(K)$ operations using cumulative sums of the sorted top $K$ values.
Similarly, the lifted top-mean $T = \mathbb{E}[\max(X, Z)]$ in Eq.~(\ref{eq-topmean}) equals
\begin{equation}
\label{eq-app-topmean}
T = \frac{1}{K^2} \sum_{m=1}^{K} (2K - 2m + 1) \, g_{(m)}.
\end{equation}
Because $Y$ is strictly increasing in $g$, within-image pixel order and ties are preserved identically.

\subsection{Order-Invariant Normal-Reference Body $A$}

Let $N$ be the number of clean training reference images in a category.
Each query image has scalar observations $(U, T)$, where $U$ is the excess length of Eq.~(\ref{eq-excess}) and $T$ is given by Eq.~(\ref{eq-app-topmean}).
Each clean reference image $i \in \{1, \dots, N\}$ has leave-one-out observations $(U_i, T_i)$.
The differences in $U$ and $T$ to reference $i$, each divided by the distance from the mean to the maximum of the references, are the standardized differences $x_i$ and $y_i$. They yield $m_i = \max(0, x_i, y_i)$, $a_i = \max(x_i, 0)$, and $b_i = \max(-y_i, 0)$.
The unnormalized body score $\tilde{A}$ averages $\sqrt{m_i^2 + a_i b_j}$ over all $N^2$ ordered pairs $(i, j)$, making $\tilde{A}$ invariant to the ordering of the reference bank.
For training reference $k$, $\tilde{A}_k$ excludes $k$ from both sums and divides by $(N - 1)^2$.
The normalized body score is $A = \tilde{A} / \max_{1 \le k \le N} \tilde{A}_k$.

In ablation I6, $A$ is replaced by $T / \max_{1 \le k \le N} T_k$, while $V_1$ still uses $(U, T)$ against $(U_i, T_i)$.
In ablation I7, $T$ is replaced by the unlifted top-655 mean $\bar{g}_K = \frac{1}{K} \sum_{m=1}^{K} g_{(m)}$ for both query and references when computing $\tilde{A}$ and $A$, while $Y$ and $V_1$ remain unchanged.

\subsection{Excess Length and Additive Terms}
\label{app-terms}

\paragraph{Excess length.}
Let $H$ hold the largest value of the normal maps at each location. The excess length of a test image is
\begin{equation}
\label{eq-excess}
U = \bigl\| (G-H)_+ \bigr\|_2 \,\sqrt{(1+\eta)(1+\kappa)} .
\end{equation}
The number $\eta\in[0,1]$ measures how far the squared excess coincides with the luminance edges of the image beyond chance, as a normalized correlation on a $64\times64$ grid. The number $\kappa\in[-1,1]$ measures whether the changes of the log residual between successive translated windows agree, weighted by the excess.
For a clean reference $i$, $H$ is taken over the other normal maps, and $U_i$ is the length without the two factors.

\paragraph{Additive terms.}
$C_{\mathrm{add}}$ is the sum of three terms. Each is zero unless the test image exceeds what the normal images show when each of them is left out in turn.
\begin{itemize}
\item \emph{Absent parts.} Every DINOv3 token of a normal template, the medoid of the training images, is matched to its nearest token in the test image. Let $q$ be the largest excess of these distances over their normal maximum, divided by the largest leave-one-out excess. The term is $(q-1)_+$.
\item \emph{Color range.} Let $q$ be the largest distance by which the chroma values of the image at 512 pixels leave the box of all normal chroma values, divided by the largest leave-one-out distance. The term is $(q-1)_+$.
\item \emph{Color along lines.} Six color components, each channel above or below the middle one, are summed along rows, columns and both diagonals. The length of their excess over the normal maximum, minus its largest leave-one-out value, is divided by the length of that maximum and multiplied by the frequency with which normal images show the component there. The term is the largest value over components and directions.
\end{itemize}

\subsection{DINOv3 Inputs, Multiplier and Penalties}

In the upstream residual extractor, position sampling selects 512 of 4,096 locations using a deterministic rule that depends on seed, dataset, category, image index, layer, and bank.
Order independence of TARA therefore holds only after per-image residuals are fixed.

Frozen DINOv3 B/16 \citep{simeoni2025dinov3} takes a separate $512 \times 512$ input image with $16 \times 16$-pixel patches, evaluated at block 10 in eight-image batches to produce a $32 \times 32$ token grid.
A separate $1024 \times 1024$ RGB raster is partitioned into $32 \times 32$-pixel cells aligned with that token grid for local optical checks.
That $1024 \times 1024$ raster is never fed into DINOv3.

The energy $e_t$ uses both encoders. For token $t$ of the test image, let $d_t$ be the DINOv3 distance to its nearest normal token $k$. Let $r_t$ be the distance from $k$ to the nearest token of any other normal image, and $\rho_t$ the distance from $k$ to the nearest token of the test image itself. The ratio $H_t = \max(d_t / r_t,\, d_t / \rho_t)$ exceeds one if the token lies farther from $k$ than normal tokens do, or if another part of the test image matches $k$ better.
For a location $j$ of the map, let $\alpha_j$ be the fraction of normal training images whose largest residual is exceeded at $j$ in all four DINOv2 layers, averaged over the translated windows.
With $\mu_j$ the probability that the location attaining $\max(X, Z)$ is $j$,
\begin{equation}
\label{eq-energy}
e_t = \sum_{j \in t} \mu_j \Bigl[ (1 - \alpha_j) \bigl(H_t^2 - 1\bigr)_+^2 + \alpha_j H_t^4 \Bigr] .
\end{equation}
This is the second moment of a variable that equals $H_t^2$ when all four layers agree that the location is abnormal, and $(H_t^2 - 1)_+$ otherwise.

When $V_1 = 1$ and $V_2 = 0$, two retention factors $u \in (0, 1]$ and $v \in [0, 1]$ are evaluated.
For token coordinates $z_t$ with the masses $\mu_t$, the spatial majority radius $r$ is the smallest nonnegative integer such that some lattice point $z$ on the $32 \times 32$ grid satisfies
\begin{equation}
\label{eq-radius}
\sum_t \mu_t \, \mathbf{1}\{\|z_t - z\|_\infty \le r\} > \frac{1}{2},
\end{equation}
giving $u = 1 / \max(1, r)$.
For the optical-covariance factor, the token that maximizes $\mu_t (H_t^2-1)_+^2$ selects one $32 \times 32$-pixel cell in the $1024 \times 1024$ RGB raster.
The cell is averaged into $4 \times 4$ blocks with 0.5 added per RGB channel, and $C$ is the harmonic-mean-weighted squared correlation between mean log-luminance and the three cyclic channel-pair log-ratios.
The optical retention factor is $v = (1 - C) / C$ if $C > 1/2$ and $v = 1$ otherwise.

The score uses only the smaller of the two penalties, $\min(1-u,1-v)$, which multiplies $AB$ by $\max(u,v)$.

\subsection{Single-Token Upper Bound and Boundary Cases of $B$}

On the $32 \times 32$ DINOv3 token grid, $\mu_t \ge 0$ satisfies $\sum_t \mu_t = 1$ and $e_t \ge 0$ is the energy of Eq.~(\ref{eq-energy}).
With $E = \sum_k e_k$ and $p_t = e_t / E$, Eq.~(\ref{eq-dinov3-b}) defines
\begin{equation}
B^4 = \sum_t \frac{e_t}{E} \frac{E - e_t}{1 - \mu_t}.
\end{equation}
Boundary cases set $B = 0$ whenever $E = 0$ or $1 - \mu_t = 0$ for any active token.
If $e_t = c \, \mu_t$ for all $t$, then $E = c$ and $E - e_t = c(1 - \mu_t)$, so $B^4 = \sum_t p_t c = c$.
To verify the single-token bound in Appendix~\ref{app-algo}, fix all $e_t$ for $t \ne s$ and let $E_{-s} = \sum_{t \ne s} e_t$.
Then
\begin{equation}
\begin{aligned}
B^4 &= \frac{e_s}{E} \frac{E_{-s}}{1 - \mu_s} + \sum_{t \ne s} \frac{e_t}{E} \frac{E - e_t}{1 - \mu_t} \\
&\le \frac{E_{-s}}{1 - \mu_s} + \sum_{t \ne s} \frac{e_t}{1 - \mu_t} \\
&= \sum_{t \ne s} e_t \left( \frac{1}{1 - \mu_s} + \frac{1}{1 - \mu_t} \right),
\end{aligned}
\end{equation}
using $e_s / E \le 1$ and $(E - e_t) / E \le 1$.
Thus raising a single token energy $e_s$ arbitrarily cannot push $B^4$ beyond a finite bound determined solely by the remaining tokens.

\section{Components and Variants of TARA}
\label{app-lineage}

Table~\ref{tab-app-dev} lists the main stages, all with one memory per layer.
The larger input and the four translated windows raise pixel AP and leave image AUROC almost unchanged. The lift of Eq.~(\ref{eq-lift}) and the scoring rule then improve the ranking.
Two further variants change the comparison with the references. Variant 1 compares several top means instead of one, and variant 2 compares the arrangement of the strongest responses over the four layers. Both also attenuate the background of the map.
They reach a higher image AUROC on VisA than TARA, which is the simplest of the three.

\begin{table}[h]
\centering
\caption{Components of TARA at seed 0 (metrics in \% except \emph{Errors}, which counts misordered pairs of a normal and a defective image, out of 39,607 on MVTec AD and 96,200 on VisA). The first row averages the maps of the four layers as ProCon does, and the other rows use their geometric mean.}
\label{tab-app-dev}
\small
\begin{tabular}{lcccccccc}
\toprule
& \multicolumn{4}{c}{MVTec AD} & \multicolumn{4}{c}{VisA} \\
\cmidrule(lr){2-5}\cmidrule(lr){6-9}
Stage & I-AUROC & P-AP & AUPRO & Errors & I-AUROC & P-AP & AUPRO & Errors \\
\midrule
Reference, 392 px, one memory & 99.651 & 74.992 & 95.073 & 173 & 98.449 & 56.444 & 93.909 & 1,636 \\
896 px, four windows & 99.694 & 80.908 & 96.421 & 165 & 98.246 & 64.504 & 96.302 & 1,879 \\
+ lift & 99.792 & 81.025 & 96.426 & 117 & 98.945 & 66.203 & 96.427 & 1,132 \\
TARA & 100.000 & 81.025 & 96.426 & 0 & 99.020 & 66.203 & 96.427 & 999 \\
\midrule
Variant 1 & 100.000 & 81.819 & 96.861 & 0 & 99.331 & 67.222 & 96.383 & 718 \\
Variant 2 & 100.000 & 81.752 & 96.918 & 0 & 99.325 & 67.096 & 96.490 & 727 \\
\bottomrule
\end{tabular}
\end{table}

\paragraph{Transfer of the variants.}
Table~\ref{tab-app-pilot} compares all rules on KSDD2 and on audiojack, the category of Real-IAD that served as a pilot.
Variant 2 is the only rule for which the intervals of both gains over F exclude zero, with 1.549 points of image AUROC ($[0.132, 3.254]$) and 3.681 points of pixel AP ($[1.689, 6.002]$).
On audiojack all three rules raise item AUROC by about 1.6 points over F and differ from each other by less than 0.15 points in view AUROC.

\begin{table}[h]
\centering
\caption{All rules on one category of Real-IAD and on KSDD2 at seed 0 (\%). \emph{Item} is item AUROC under the maximum over five views.}
\label{tab-app-pilot}
\small
\begin{tabular}{lccccccc}
\toprule
& \multicolumn{4}{c}{Real-IAD audiojack (3,815 views)} & \multicolumn{3}{c}{KSDD2 (1,004 images)} \\
\cmidrule(lr){2-5}\cmidrule(lr){6-8}
Rule & I-AUROC & P-AP & AUPRO & Item & I-AUROC & P-AP & AUPRO \\
\midrule
F & 92.667 & 58.731 & 97.055 & 95.698 & 93.992 & 74.448 & 85.900 \\
TARA & 93.133 & 76.743 & 97.869 & 97.279 & 95.432 & 76.967 & 88.888 \\
Variant 1 & 93.240 & 76.968 & 97.047 & 97.335 & 95.437 & 78.521 & 91.901 \\
Variant 2 & 93.273 & 77.184 & 97.389 & 97.351 & 95.541 & 78.129 & 91.990 \\
\bottomrule
\end{tabular}
\end{table}

\paragraph{Cost.}
On KSDD2 the 896-pixel maps with four windows took 1 h 46 min on one GPU, compared with 14 min for the maps of F. The remaining steps of TARA took about 10 min. These are single runs on a shared cluster.

\section{Evaluation Details}
\label{app-num}

\paragraph{Masks of KSDD2.}
Test masks are resized to $448\times448$, cropped to the central $392\times392$ pixels and resampled to $256\times256$ with nearest neighbors, as for the other benchmarks.
An image counts as defective if its original mask has a positive pixel. Two defective images have their defect outside the crop and remain in the test set.

\paragraph{Numerical precision.}
The order in which the top 655 values are summed changes scores by at most $1.2\times10^{-7}$. On the 3,815 views of audiojack this creates or removes at most one tie and reverses no pair.
AUPRO was checked against exact rational arithmetic on all 30 Real-IAD categories, and the largest difference is $2.9\times10^{-12}$.
With TF32 enabled, a mode that computes matrix products with 10-bit mantissas, the residuals of an image also depend on how many images share its batch. We therefore compare only scores that were computed with the same batch layout.

\section{Products of Two Detectors}
\label{app-pairs}

\paragraph{Sign of the change.}
The sign of the change under anchoring agrees with the quality gap in 17 of the 20 ordered pairs on Real-IAD and in 33 of the 40 on MVTec AD and VisA.

\paragraph{Details.}
The separations $d_j$ are $\sqrt2\,\Phi^{-1}$ of the AUROC, clipped to $[0.001, 0.999]$, and $R$ is the correlation matrix of normal scores of the ranks, averaged over the two classes. Table~\ref{tab-app-pairs} lists all pairs.
The z-scores use the mean and the standard deviation of the clean references and are not clipped.
For pairs, a sum that may choose its weights on the test images of each category would reach 91.82\% on Real-IAD, 98.47\% on MVTec AD and 95.87\% on VisA. Between 0.4 and 1.1 points thus remain for methods that estimate the quality of a score.
The product of all five detectors reaches 91.61\% on Real-IAD, 98.49\% on MVTec AD and 95.05\% on VisA, and the formula is off by at most 0.23 points. The sum of all z-scores reaches 92.28, 98.59 and 95.85\%.

\paragraph{Other rules.}
The robust z-score uses the median and 1.4826 times the median absolute deviation. Min-max scaling maps the smallest and the largest reference to 0 and 1 and does not clip test scores. The rank rule replaces a score by the normal quantile of its rank among the references. The decorrelated sum uses the weights of Eq.~(\ref{eq-opt}) with $d_j=1$ for all scores, where $R_0$ is the correlation of the reference scores.

\paragraph{Optimal nonnegative weights.}
Let $R_0$ be positive definite and let some $d_j$ be positive. The maximizers of Eq.~(\ref{eq-opt}) are then the positive multiples of the unique solution of
\begin{equation}
\label{eq-nnls}
\min_{c\,\ge\,0}\; \tfrac12\, c^{\top}\! R_0\, c - d^{\top} c .
\end{equation}
To see this, fix a direction $c\ge0$ with $c^{\top}d>0$. Over all $t>0$, the objective at $tc$ is smallest for $t=c^{\top}d/(c^{\top}\!R_0c)$, with the value $-\tfrac12\,(c^{\top}d)^2/(c^{\top}\!R_0c)$. Directions with $c^{\top}d\le0$ cannot reach a negative value, and at least one direction does because some $d_j>0$. Minimizing over the direction thus maximizes the ratio in Eq.~(\ref{eq-opt}), and the minimizer is unique because the objective is strictly convex.
With $R_0=LL^{\top}$ the problem is the nonnegative least squares problem $\min_{c\ge0}\lVert L^{\top}c-L^{-1}d\rVert^2$.
Its solution is $R_0^{-1}d$ if this vector has no negative entry. If it has one, setting that entry to zero is optimal for two scores but not in general. For three scores with $d=(2,1,\tfrac12)$ and the correlations $\rho_{12}=0.8$, $\rho_{13}=0.3$ and $\rho_{23}=0.6$, the second entry of $R_0^{-1}d$ is negative. Setting it to zero gives a predicted AUROC of 91.4\%, and the solution of Eq.~(\ref{eq-nnls}), which uses the first score alone, gives 92.1\%.
If no $d_j$ is positive, we use equal weights.

\paragraph{Few labeled defects.}
Table~\ref{tab-app-few} gives the AUROC behind Table~\ref{tab-few}. The AUROC of $k$ defects against $n$ references is clipped to $[1/(2kn'),\,1-1/(2kn')]$ with $n'=\min(n,200)$, and $R_0$ is computed from the normal scores of the ranks, with $10^{-3}$ added to its diagonal. Logistic regression uses the z-scores of the $k$ defects and of at most 500 references with balanced class weights and unit regularization.
Every category has at least $k+5$ defects, so none is left out.
Eq.~(\ref{eq-opt}) beats the sum from ten defects on (and from five on MVTec AD and VisA), and beats logistic regression and the chosen detector at every $k$, each on average on every benchmark.
For all five detectors of a benchmark together, ten defects change AUROC by $+0.17$, $+0.68$ and $-0.10$ points on MVTec AD, VisA and Real-IAD.

\begin{table}[!htbp]
\centering
\caption{Triples of detectors with weights from $k$ labeled defects per category. AUROC (\%) as means over triples, categories and ten draws. \emph{Gain} is Eq.~(\ref{eq-opt}) minus the sum in points, with 95\% intervals over categories.}
\label{tab-app-few}
\footnotesize
\setlength{\tabcolsep}{6pt}
\begin{tabular}{@{}lcccccc@{}}
\toprule
Benchmark & $k$ & Sum & Eq.~(\ref{eq-opt}) & Logistic & Best detector & Gain \\
\midrule
MVTec AD & 2 & 98.41 & 98.36 & 98.03 & 98.05 & $-0.05$ {\scriptsize[$-$0.23, 0.10]} \\
 & 5 & 98.39 & 98.50 & 98.25 & 98.16 & $+0.10$ {\scriptsize[$-$0.04, 0.32]} \\
 & 10 & 98.38 & 98.55 & 98.47 & 98.19 & $+0.17$ {\scriptsize[$-$0.01, 0.40]} \\
 & 20 & 98.42 & 98.64 & 98.59 & 98.41 & $+0.22$ {\scriptsize[0.02, 0.47]} \\
\midrule
VisA & 2 & 95.43 & 95.77 & 93.56 & 95.22 & $+0.34$ {\scriptsize[$-$0.06, 0.81]} \\
 & 5 & 95.36 & 96.01 & 95.35 & 95.56 & $+0.65$ {\scriptsize[0.11, 1.30]} \\
 & 10 & 95.42 & 96.23 & 96.00 & 95.80 & $+0.81$ {\scriptsize[0.20, 1.54]} \\
 & 20 & 95.42 & 96.28 & 96.21 & 95.87 & $+0.86$ {\scriptsize[0.25, 1.60]} \\
\midrule
Real-IAD views & 2 & 91.81 & 91.44 & 87.48 & 90.43 & $-0.37$ {\scriptsize[$-$0.59, $-$0.19]} \\
 & 5 & 91.82 & 91.63 & 89.60 & 90.70 & $-0.18$ {\scriptsize[$-$0.39, 0.01]} \\
 & 10 & 91.81 & 91.90 & 91.05 & 91.16 & $+0.09$ {\scriptsize[$-$0.10, 0.26]} \\
 & 20 & 91.82 & 92.01 & 91.59 & 91.30 & $+0.19$ {\scriptsize[0.00, 0.39]} \\
\bottomrule
\end{tabular}
\end{table}

\begin{table}[!htbp]
\centering
\caption{All 30 pairs of detectors. Columns give the AUROC of each score alone (\%), the coefficients of variation on clean references, the mean rank correlation within the classes, and the measured and predicted AUROC of the product and of the sum of z-scores. All entries are means over categories. The prediction is made within each category and then averaged.}
\label{tab-app-pairs}
\footnotesize
\setlength{\tabcolsep}{4.5pt}
\begin{tabular}{@{}lccccccccc@{}}
\toprule
& \multicolumn{2}{c}{Alone} & \multicolumn{2}{c}{Weight} & & \multicolumn{2}{c}{Product} & \multicolumn{2}{c}{Sum} \\
\cmidrule(lr){2-3}\cmidrule(lr){4-5}\cmidrule(lr){7-8}\cmidrule(l){9-10}
Pair & First & Second & $c_1$ & $c_2$ & $\rho$ & Measured & Pred. & Measured & Pred. \\
\midrule
\multicolumn{10}{@{}l}{\emph{Real-IAD views}} \\
ProCon $\times$ PatchCore & 91.80 & 89.65 & 0.046 & 0.067 & 0.75 & 91.73 & 91.81 & 91.98 & 92.07 \\
ProCon $\times$ AnomalyDINO & 91.80 & 89.95 & 0.046 & 0.230 & 0.81 & 90.81 & 90.79 & 91.63 & 91.86 \\
ProCon $\times$ CLIP & 91.80 & 82.87 & 0.046 & 0.187 & 0.60 & 87.41 & 86.54 & 90.71 & 90.32 \\
ProCon $\times$ ProCon 896 & 91.80 & 91.62 & 0.046 & 0.048 & 0.91 & 92.02 & 92.09 & 92.02 & 92.09 \\
PatchCore $\times$ AnomalyDINO & 89.65 & 89.95 & 0.067 & 0.230 & 0.61 & 91.46 & 91.35 & 91.80 & 91.94 \\
PatchCore $\times$ CLIP & 89.65 & 82.87 & 0.067 & 0.187 & 0.58 & 87.82 & 86.89 & 89.47 & 89.16 \\
PatchCore $\times$ ProCon 896 & 89.65 & 91.62 & 0.067 & 0.048 & 0.72 & 91.92 & 91.90 & 92.10 & 92.10 \\
AnomalyDINO $\times$ CLIP & 89.95 & 82.87 & 0.230 & 0.187 & 0.57 & 89.88 & 89.74 & 89.75 & 89.42 \\
AnomalyDINO $\times$ ProCon 896 & 89.95 & 91.62 & 0.230 & 0.048 & 0.76 & 91.00 & 90.94 & 91.84 & 92.02 \\
CLIP $\times$ ProCon 896 & 82.87 & 91.62 & 0.187 & 0.048 & 0.59 & 87.80 & 86.72 & 90.78 & 90.30 \\
\midrule
\multicolumn{10}{@{}l}{\emph{MVTec AD}} \\
DINOv2 $\times$ DINOv3 & 98.44 & 98.32 & 0.033 & 0.038 & 0.84 & 98.59 & 98.59 & 98.60 & 98.60 \\
DINOv2 $\times$ CLIP & 98.44 & 97.81 & 0.033 & 0.030 & 0.69 & 98.55 & 98.56 & 98.62 & 98.61 \\
DINOv2 $\times$ Supervised & 98.44 & 96.63 & 0.033 & 0.039 & 0.65 & 98.13 & 98.11 & 98.23 & 98.22 \\
DINOv2 $\times$ WRN50 & 98.44 & 95.10 & 0.033 & 0.079 & 0.56 & 97.78 & 97.62 & 98.40 & 98.30 \\
DINOv3 $\times$ CLIP & 98.32 & 97.81 & 0.038 & 0.030 & 0.69 & 98.49 & 98.59 & 98.48 & 98.61 \\
DINOv3 $\times$ Supervised & 98.32 & 96.63 & 0.038 & 0.039 & 0.67 & 98.12 & 98.14 & 98.16 & 98.16 \\
DINOv3 $\times$ WRN50 & 98.32 & 95.10 & 0.038 & 0.079 & 0.56 & 97.89 & 97.83 & 98.28 & 98.33 \\
CLIP $\times$ Supervised & 97.81 & 96.63 & 0.030 & 0.039 & 0.76 & 97.58 & 97.66 & 97.68 & 97.78 \\
CLIP $\times$ WRN50 & 97.81 & 95.10 & 0.030 & 0.079 & 0.55 & 96.96 & 97.25 & 97.82 & 97.99 \\
Supervised $\times$ WRN50 & 96.63 & 95.10 & 0.039 & 0.079 & 0.57 & 96.59 & 96.83 & 96.93 & 97.12 \\
\midrule
\multicolumn{10}{@{}l}{\emph{VisA}} \\
DINOv2 $\times$ DINOv3 & 96.12 & 96.31 & 0.046 & 0.051 & 0.88 & 96.51 & 96.61 & 96.52 & 96.61 \\
DINOv2 $\times$ CLIP & 96.12 & 94.28 & 0.046 & 0.031 & 0.71 & 96.41 & 96.45 & 96.36 & 96.36 \\
DINOv2 $\times$ Supervised & 96.12 & 92.65 & 0.046 & 0.043 & 0.68 & 95.83 & 95.97 & 95.79 & 95.94 \\
DINOv2 $\times$ WRN50 & 96.12 & 85.09 & 0.046 & 0.108 & 0.56 & 91.83 & 91.60 & 94.22 & 94.12 \\
DINOv3 $\times$ CLIP & 96.31 & 94.28 & 0.051 & 0.031 & 0.72 & 96.43 & 96.56 & 96.32 & 96.41 \\
DINOv3 $\times$ Supervised & 96.31 & 92.65 & 0.051 & 0.043 & 0.69 & 95.90 & 96.06 & 95.80 & 95.95 \\
DINOv3 $\times$ WRN50 & 96.31 & 85.09 & 0.051 & 0.108 & 0.55 & 92.32 & 92.04 & 94.35 & 94.23 \\
CLIP $\times$ Supervised & 94.28 & 92.65 & 0.031 & 0.043 & 0.75 & 94.19 & 94.45 & 94.30 & 94.58 \\
CLIP $\times$ WRN50 & 94.28 & 85.09 & 0.031 & 0.108 & 0.52 & 89.57 & 89.51 & 92.70 & 92.85 \\
Supervised $\times$ WRN50 & 92.65 & 85.09 & 0.043 & 0.108 & 0.52 & 89.71 & 89.65 & 91.64 & 91.74 \\
\bottomrule
\end{tabular}
\end{table}

\section{A New Category without Labels}
\label{app-new}

Table~\ref{tab-app-new} gives the AUROC of all rules on a category that has clean references only. The other categories provide the labels. For Eq.~(\ref{eq-opt}) they provide $d$, as a mean over categories, and $R_0$ comes from the references of the new category. Logistic regression is trained on the z-scores of all their test images with balanced classes. \emph{Best detector} is the one with the highest mean AUROC on them.
The formula and logistic regression are within 0.05 points of each other on every benchmark when the labels come from the same benchmark. From MVTec AD to VisA, logistic regression is 0.37 points better.
The transfer concerns the weights. How much the product and the sum will differ on one new category is harder to foresee. On Real-IAD Eq.~(\ref{eq-pred}) has a mean absolute error of 0.88 points for this difference, and the mean difference on the other categories yields 0.75 points.

\begin{table}[!htbp]
\centering
\caption{Fusion for a new category without labels. AUROC (\%) as means over all pairs and triples of detectors and over categories. The gain is Eq.~(\ref{eq-opt}) minus the sum in points, with 95\% intervals over categories. Real-IAD is scored by single views.}
\label{tab-app-new}
\footnotesize
\setlength{\tabcolsep}{6pt}
\begin{tabular}{@{}lccccc@{}}
\toprule
& \multicolumn{3}{c}{Labels from other categories} & \multicolumn{2}{c}{Labels from the other benchmark} \\
\cmidrule(lr){2-4}\cmidrule(l){5-6}
Rule & MVTec AD & VisA & Real-IAD & MVTec AD & VisA \\
\midrule
Product & 98.03 & 94.14 & 90.52 & 98.03 & 94.14 \\
Sum of z-scores & 98.27 & 95.10 & 91.51 & 98.27 & 95.10 \\
Best detector & 98.22 & 95.77 & 91.36 & 98.19 & 95.73 \\
Logistic regression & \textbf{98.36} & \textbf{95.84} & \textbf{91.82} & 98.36 & \textbf{95.84} \\
Eq.~(\ref{eq-opt}) & 98.34 & 95.79 & \textbf{91.82} & \textbf{98.41} & 95.47 \\
\midrule
Gain over the sum & $+0.07$ & $+0.69$ & $+0.31$ & $+0.14$ & $+0.37$ \\
 & {\scriptsize[$-$0.04, 0.20]} & {\scriptsize[0.20, 1.31]} & {\scriptsize[0.17, 0.46]} & {\scriptsize[$-$0.09, 0.41]} & {\scriptsize[0.10, 0.69]} \\
\bottomrule
\end{tabular}
\end{table}

\section{Medical Images}
\label{app-medical}

We use three benchmarks of BMAD \citep{bao2024bmad} with their splits. Brain MRI has 7,500 normal training images and 3,715 test images, liver CT 1,542 and 1,493, and retinal OCT 4,297 and 1,805. The validation images are not used.
The detectors are those of Section~\ref{sec-test} without any change, and all training images serve as references. Table~\ref{tab-medical-app} lists the AUROC and the coefficient of variation of each detector.

Subtracting the reference median raises the AUROC of a product if it is applied to the better score and lowers it if applied to the weaker one in 56 of 60 ordered pairs.
Where the coefficients of variation are close to each other, a product is close to an equally weighted sum. Product and sum of z-scores then differ by at most 0.20 points on average, and the largest loss against the best detector is 8.2 points for the product and 7.9 for the sum.
The powers in Table~\ref{tab-medical} cover all 20 ordered pairs of a benchmark, and the coefficient of variation is measured on the references after the power is applied.

\begin{table}[H]
\centering
\caption{Five detectors on medical images. AUROC (\%) of each detector alone, its coefficient of variation on normal references, and the mean AUROC over the 20 pairs and triples for the product and for the sum of z-scores.}
\label{tab-medical-app}
\small
\setlength{\tabcolsep}{4pt}
\begin{tabular}{@{}l*{12}{c}@{}}
\toprule
& \multicolumn{5}{c}{AUROC alone} & \multicolumn{5}{c}{Coefficient of variation} & \multicolumn{2}{c}{Combined} \\
\cmidrule(lr){2-6}\cmidrule(lr){7-11}\cmidrule(l){12-13}
Benchmark & DINOv2 & DINOv3 & CLIP & ViT & WRN50 & DINOv2 & DINOv3 & CLIP & ViT & WRN50 & Product & Sum \\
\midrule
Brain MRI & 79.07 & 69.46 & 85.67 & 90.67 & 91.01 & 0.051 & 0.053 & 0.032 & 0.051 & 0.078 & 87.50 & 87.45 \\
Liver CT & 72.40 & 69.79 & 65.28 & 55.80 & 62.31 & 0.086 & 0.093 & 0.078 & 0.101 & 0.110 & 65.62 & 65.81 \\
Retinal OCT & 93.09 & 94.76 & 90.70 & 88.65 & 91.65 & 0.042 & 0.044 & 0.024 & 0.043 & 0.089 & 93.02 & 93.00 \\
\bottomrule
\end{tabular}
\end{table}

\section{Tabular Data}
\label{app-tabular}

\paragraph{ADBench.}
We use all 47 classical datasets of ADBench \citep{han2022adbench}. Repeated rows are removed, because a repeated training row has distance zero. Each split draws at most 10{,}000 normal and 2{,}500 anomalous rows.
Half of the normal rows fit the detectors, a quarter serve as clean references and a quarter are tested. Features are standardized on the fitted half, and all values are means over 20 random splits.
The detectors are the distance to the fifth neighbor, the local outlier factor \citep{breunig2000lof}, an isolation forest with 200 trees \citep{liu2008isolation}, the Mahalanobis distance with a shrunk covariance \citep{ledoit2004well} and the norm of the PCA residual at 90\% of the variance. We run them in scikit-learn \citep{pedregosa2011scikit} without tuning.
Because additive shifts alter implicit multiplicative weights, we record the exact positive score mappings. 5-NN uses the Euclidean distance to the fifth nearest neighbor. LOF and isolation forest negate scikit-learn's \texttt{score\_samples} (yielding positive local outlier factors and scores in $(0,1]$, respectively). Mahalanobis uses the square root of the Ledoit-Wolf squared distance, and PCA uses the $\ell_2$ reconstruction residual norm. All scores are floored at $10^{-9}$ before taking logarithms.
On http and smtp, which have three features, the PCA leaves no residual, and we form the products of the other four detectors.

Table~\ref{tab-adbench} lists the results. The formula is more accurate than equal weights on 44 of the 47 datasets, and it names the better of product and sum of z-scores for 85\% of the products.
The error is 0.44 points if every $c_j$ of a product is at most 0.5 and 0.94 if one exceeds 1. The standard deviation of $\log s_j$ gives 0.42 and 0.64, respectively, and 0.54 over all products. For the 60 products of industrial image detectors the two weights are nearly equally accurate, with 0.19 and 0.21 points.
The largest error is 7.7 points, for the local outlier factor and the PCA residual on cover, where equal weights miss by 16.7 points.
If one of two scores is cubed as in Table~\ref{tab-medical}, the mean error is 1.03 points with $c_j$, 0.43 with the standard deviation of $\log s_j$ and 2.14 with equal weights.
On average over the datasets the sum of z-scores reaches an AUROC of 83.2\% and the product 82.6\%.

\begin{table}[p]
\centering
\caption{Five classical detectors on the 47 tabular datasets of ADBench. Columns give counts after removing duplicate rows, standalone AUROC (\%), reference coefficients of variation, mean absolute prediction error (points) over all pairs and triples, and mean AUROC (\%) for the product and z-score sum. \emph{Log} uses $q_j = \mathrm{SD}_{\mathrm{ref}}(\log s_j)$ in place of $c_j$. The bottom row averages equally over the 47 datasets (whereas Section~\ref{sec-test} weights by the 920 products: 0.66, 0.54, and 1.99 points).}
\label{tab-adbench}
\scriptsize
\setlength{\tabcolsep}{2.3pt}
\begin{tabular}{@{}l*{3}{r}*{15}{c}@{}}
\toprule
& & & & \multicolumn{5}{c}{AUROC alone} & \multicolumn{5}{c}{Coefficient of variation} & \multicolumn{3}{c}{Error} & \multicolumn{2}{c}{Combined} \\
\cmidrule(lr){5-9}\cmidrule(lr){10-14}\cmidrule(lr){15-17}\cmidrule(l){18-19}
Dataset & Normal & Anom. & Feat. & 5-NN & LOF & Forest & Mahal. & PCA & 5-NN & LOF & Forest & Mahal. & PCA & $c_j$ & Log & Equal & Product & Sum \\
\midrule
ALOI & 48026 & 1508 & 27 & 60.3 & 62.6 & 54.0 & 56.0 & 56.1 & 3.87 & 0.42 & 0.15 & 2.30 & 2.75 & 0.36 & 0.19 & 1.27 & 58.42 & \textbf{58.50} \\
annthyroid & 6528 & 534 & 6 & 93.2 & 94.7 & 91.1 & 83.4 & 59.9 & 1.54 & 0.20 & 0.15 & 0.91 & 4.02 & 2.10 & 0.62 & 6.62 & 82.20 & \textbf{90.33} \\
backdoor & 85141 & 1879 & 196 & 89.5 & 93.1 & 82.7 & 88.2 & 86.6 & 2.28 & 1.18 & 0.12 & 0.99 & 0.91 & 1.64 & 1.28 & 1.56 & \textbf{89.49} & 88.32 \\
breastw & 213 & 236 & 9 & 98.0 & 97.0 & 98.7 & 97.7 & 86.6 & 1.04 & 0.52 & 0.19 & 0.85 & 1.01 & 0.52 & 0.24 & 1.22 & 96.64 & \textbf{97.48} \\
campaign & 36537 & 4639 & 62 & 78.4 & 68.6 & 73.8 & 79.0 & 77.1 & 0.46 & 0.24 & 0.07 & 0.49 & 0.58 & 0.63 & 0.44 & 0.96 & \textbf{79.12} & 78.91 \\
cardio & 1647 & 175 & 21 & 93.0 & 91.9 & 95.1 & 94.9 & 87.1 & 0.45 & 0.16 & 0.10 & 0.47 & 0.67 & 0.12 & 0.14 & 1.16 & 93.18 & \textbf{94.17} \\
Cardiotocography & 1646 & 466 & 21 & 72.7 & 76.8 & 81.4 & 75.8 & 64.4 & 0.44 & 0.15 & 0.10 & 0.47 & 0.65 & 0.23 & 0.25 & 2.83 & 73.21 & \textbf{75.82} \\
celeba & 111518 & 3597 & 39 & 69.2 & 53.9 & 60.2 & 73.3 & 64.9 & 0.18 & 0.05 & 0.07 & 0.16 & 0.38 & 0.51 & 0.47 & 2.27 & \textbf{67.75} & 67.04 \\
census & 204895 & 18541 & 500 & 60.4 & 53.7 & 47.2 & 60.9 & 58.7 & 0.79 & 0.67 & 0.06 & 0.71 & 0.86 & 0.36 & 0.13 & 2.10 & \textbf{58.83} & 56.76 \\
cover & 283301 & 2747 & 10 & 96.7 & 99.1 & 86.4 & 95.3 & 62.3 & 0.35 & 0.10 & 0.10 & 0.36 & 0.83 & 1.48 & 1.67 & 5.47 & 89.09 & \textbf{94.61} \\
donors & 27754 & 7667 & 10 & 98.5 & 99.8 & 75.9 & 69.4 & 78.3 & 1.97 & 0.25 & 0.15 & 0.38 & 0.61 & 1.10 & 1.32 & 1.13 & 94.46 & \textbf{94.58} \\
fault & 1268 & 673 & 27 & 80.1 & 66.1 & 65.8 & 71.3 & 71.9 & 1.51 & 1.17 & 0.09 & 2.33 & 1.89 & 0.63 & 0.40 & 1.33 & \textbf{74.29} & 72.39 \\
fraud & 275188 & 473 & 29 & 95.7 & 95.3 & 94.8 & 95.4 & 93.6 & 0.77 & 0.23 & 0.11 & 0.62 & 2.76 & 0.14 & 0.38 & 0.74 & 95.20 & \textbf{95.57} \\
glass & 204 & 9 & 7 & 86.4 & 74.8 & 79.6 & 70.9 & 70.1 & 1.95 & 0.79 & 0.20 & 1.28 & 2.17 & 0.92 & 0.70 & 1.49 & 77.65 & \textbf{78.32} \\
Hepatitis & 67 & 13 & 19 & 82.4 & 83.3 & 76.5 & 80.1 & 73.8 & 0.36 & 0.15 & 0.12 & 0.38 & 0.48 & 0.52 & 0.37 & 1.42 & 79.58 & \textbf{80.35} \\
http & 221830 & 72 & 3 & 100.0 & 100.0 & 98.9 & 100.0 & --- & 4.06 & 0.38 & 0.14 & 0.90 & --- & 0.06 & 0.05 & 0.05 & \textbf{99.99} & \textbf{99.99} \\
InternetAds & 1598 & 368 & 1555 & 72.8 & 75.5 & 40.7 & 84.6 & 87.9 & 0.56 & 0.54 & 0.04 & 0.42 & 0.56 & 0.30 & 0.33 & 5.56 & \textbf{81.26} & 77.81 \\
Ionosphere & 225 & 125 & 32 & 97.4 & 95.4 & 90.4 & 96.5 & 95.1 & 0.50 & 0.27 & 0.15 & 0.72 & 0.89 & 0.15 & 0.20 & 0.54 & 96.56 & \textbf{96.61} \\
landsat & 5102 & 1333 & 36 & 76.2 & 74.8 & 61.1 & 49.5 & 54.5 & 0.44 & 0.16 & 0.11 & 0.32 & 0.80 & 1.91 & 1.57 & 1.73 & 64.88 & \textbf{66.63} \\
letter & 1498 & 100 & 32 & 87.3 & 86.4 & 63.6 & 83.6 & 83.2 & 0.27 & 0.07 & 0.07 & 0.24 & 0.38 & 0.25 & 0.35 & 2.03 & \textbf{85.12} & 84.35 \\
Lymphography & 142 & 6 & 18 & 99.4 & 99.2 & 99.5 & 99.3 & 95.5 & 1.20 & 0.85 & 0.09 & 1.25 & 1.36 & 0.19 & 0.25 & 0.50 & 98.97 & \textbf{99.16} \\
magic.gamma & 12332 & 6573 & 10 & 82.9 & 82.9 & 77.6 & 80.1 & 81.1 & 0.48 & 0.13 & 0.11 & 0.44 & 0.72 & 0.18 & 0.10 & 0.53 & 82.58 & \textbf{82.63} \\
mammography & 7595 & 254 & 6 & 85.2 & 81.5 & 85.9 & 85.1 & 66.5 & 1.70 & 0.23 & 0.13 & 0.79 & 1.24 & 2.01 & 1.07 & 4.36 & 80.21 & \textbf{83.21} \\
mnist & 6903 & 700 & 100 & 93.8 & 92.8 & 86.5 & 92.3 & 82.0 & 1.08 & 0.73 & 0.08 & 0.90 & 0.56 & 0.37 & 0.21 & 0.59 & \textbf{92.11} & 91.58 \\
musk & 2965 & 97 & 166 & 100.0 & 100.0 & 96.2 & 100.0 & 100.0 & 0.20 & 0.05 & 0.05 & 0.17 & 0.19 & 0.05 & 0.05 & 0.08 & \textbf{100.00} & \textbf{100.00} \\
optdigits & 5066 & 132 & 64 & 94.3 & 97.3 & 81.4 & 81.2 & 77.8 & 0.66 & 0.37 & 0.06 & 0.52 & 0.37 & 1.21 & 0.40 & 1.37 & \textbf{89.56} & 88.24 \\
PageBlocks & 4883 & 510 & 10 & 96.4 & 97.1 & 92.6 & 96.1 & 95.0 & 2.50 & 0.25 & 0.19 & 1.29 & 1.30 & 0.23 & 0.16 & 0.34 & \textbf{96.56} & 96.41 \\
pendigits & 6714 & 156 & 16 & 99.9 & 99.3 & 97.1 & 85.0 & 62.6 & 0.39 & 0.13 & 0.08 & 0.28 & 0.45 & 1.15 & 1.19 & 3.28 & 93.32 & \textbf{96.88} \\
Pima & 500 & 268 & 8 & 74.2 & 70.6 & 72.6 & 72.0 & 63.8 & 0.45 & 0.22 & 0.12 & 0.47 & 1.00 & 0.26 & 0.15 & 1.87 & 70.69 & \textbf{72.38} \\
satellite & 4399 & 2036 & 36 & 87.6 & 84.3 & 80.6 & 80.3 & 80.2 & 0.36 & 0.16 & 0.07 & 0.29 & 0.56 & 0.54 & 0.66 & 1.04 & \textbf{83.45} & 83.39 \\
satimage-2 & 5732 & 69 & 36 & 99.9 & 99.6 & 99.3 & 99.5 & 99.9 & 0.39 & 0.16 & 0.08 & 0.30 & 0.55 & 0.03 & 0.03 & 0.04 & \textbf{99.89} & 99.88 \\
shuttle & 45586 & 3511 & 9 & 99.8 & 99.7 & 99.6 & 99.6 & 98.7 & 16.21 & 3.94 & 0.12 & 2.84 & 1.00 & 0.13 & 0.11 & 0.20 & \textbf{99.71} & 99.70 \\
skin & 36790 & 14654 & 3 & 98.0 & 90.3 & 67.2 & 48.7 & 43.1 & 1.00 & 0.22 & 0.12 & 0.56 & 2.86 & 1.73 & 1.41 & 9.99 & 70.91 & \textbf{81.40} \\
smtp & 71209 & 21 & 3 & 95.9 & 93.3 & 92.7 & 90.3 & --- & 5.89 & 0.82 & 0.17 & 0.79 & --- & 1.72 & 1.76 & 2.13 & \textbf{93.66} & 93.35 \\
SpamBase & 2528 & 1679 & 57 & 83.6 & 79.6 & 83.2 & 80.4 & 68.3 & 1.58 & 0.97 & 0.10 & 1.39 & 1.66 & 0.42 & 0.50 & 1.97 & 79.82 & \textbf{81.15} \\
speech & 3625 & 61 & 400 & 48.7 & 49.6 & 47.5 & 50.0 & 56.7 & 0.10 & 0.09 & 0.05 & 0.14 & 0.17 & 0.03 & 0.05 & 0.76 & \textbf{51.30} & 50.48 \\
Stamps & 309 & 31 & 9 & 93.4 & 91.9 & 94.2 & 92.8 & 92.6 & 0.85 & 0.35 & 0.14 & 0.70 & 1.11 & 0.86 & 0.97 & 1.27 & 93.35 & \textbf{93.42} \\
thyroid & 3563 & 93 & 6 & 98.5 & 96.8 & 98.8 & 97.6 & 73.1 & 1.22 & 0.22 & 0.15 & 0.84 & 1.38 & 0.72 & 1.42 & 2.33 & 94.61 & \textbf{97.48} \\
vertebral & 210 & 30 & 6 & 43.1 & 38.2 & 43.6 & 46.6 & 52.3 & 0.64 & 0.28 & 0.12 & 0.67 & 1.68 & 0.80 & 0.65 & 3.09 & \textbf{47.20} & 45.28 \\
vowels & 1406 & 46 & 12 & 97.3 & 95.6 & 78.9 & 95.3 & 95.2 & 0.26 & 0.10 & 0.07 & 0.25 & 0.43 & 0.17 & 0.19 & 0.95 & \textbf{96.38} & 95.54 \\
Waveform & 3343 & 100 & 21 & 76.2 & 76.0 & 74.1 & 58.3 & 52.6 & 0.10 & 0.06 & 0.06 & 0.15 & 0.30 & 0.73 & 0.90 & 4.58 & 66.10 & \textbf{71.39} \\
WBC & 213 & 10 & 9 & 98.9 & 97.6 & 99.4 & 98.5 & 82.3 & 1.04 & 0.52 & 0.19 & 0.85 & 1.01 & 0.88 & 0.50 & 1.74 & 96.82 & \textbf{98.20} \\
WDBC & 357 & 10 & 30 & 98.8 & 99.1 & 98.7 & 98.2 & 97.2 & 0.47 & 0.21 & 0.13 & 0.54 & 0.62 & 0.18 & 0.20 & 0.39 & 98.43 & \textbf{98.55} \\
Wilt & 4562 & 257 & 5 & 63.2 & 69.1 & 49.3 & 48.3 & 94.8 & 1.46 & 0.18 & 0.16 & 0.77 & 2.73 & 1.24 & 0.85 & 5.35 & \textbf{73.99} & 71.19 \\
wine & 119 & 10 & 13 & 96.0 & 95.8 & 90.1 & 96.6 & 94.2 & 0.29 & 0.14 & 0.08 & 0.34 & 0.43 & 0.32 & 0.27 & 0.44 & \textbf{96.08} & 95.82 \\
WPBC & 151 & 47 & 33 & 52.6 & 51.6 & 52.2 & 51.6 & 52.7 & 0.36 & 0.18 & 0.11 & 0.45 & 0.50 & 0.12 & 0.11 & 0.18 & \textbf{52.40} & 52.39 \\
yeast & 972 & 481 & 8 & 44.6 & 45.5 & 40.3 & 42.0 & 49.2 & 0.98 & 0.65 & 0.12 & 0.72 & 1.05 & 1.05 & 0.45 & 1.86 & \textbf{45.30} & 43.96 \\
\midrule
\multicolumn{14}{@{}l}{Mean over datasets} & 0.67 & 0.55 & 1.97 & 82.56 & \textbf{83.23} \\
\bottomrule
\end{tabular}
\end{table}

\clearpage
\paragraph{Classification tables.}
We repeat the test on four classification tables included in scikit-learn, namely breast cancer, digits, wine and iris. Each class serves in turn as the normal class and all other classes are anomalous, which gives 18 tasks. Digits are read as plain vectors of 64 pixel counts. In one split of iris, PCA leaves no residual, and we omit this split.
The mean error over the 80 products is 0.31 points, and 1.00 with equal weights (Table~\ref{tab-tabular}). With one of two scores cubed it is 0.43 and 1.13.
On average the sum of z-scores reaches an AUROC of 94.8\% and the product 93.9\%.

\begin{table}[H]
\centering
\caption{Five classical detectors on four classification tables. AUROC (\%) of each detector alone, its coefficient of variation on normal references, the mean absolute error of the predicted AUROC in points over the 20 pairs and triples, and their mean AUROC for the product and for the sum of z-scores.}
\label{tab-tabular}
\footnotesize
\setlength{\tabcolsep}{3.2pt}
\begin{tabular}{@{}l*{14}{c}@{}}
\toprule
& \multicolumn{5}{c}{AUROC alone} & \multicolumn{5}{c}{Coefficient of variation} & \multicolumn{2}{c}{Error} & \multicolumn{2}{c}{Combined} \\
\cmidrule(lr){2-6}\cmidrule(lr){7-11}\cmidrule(lr){12-13}\cmidrule(l){14-15}
Table & 5-NN & LOF & Forest & Mahal. & PCA & 5-NN & LOF & Forest & Mahal. & PCA & $c_j$ & Equal & Product & Sum \\
\midrule
Breast cancer & 84.31 & 87.09 & 90.06 & 82.87 & 76.60 & 0.46 & 0.22 & 0.12 & 0.54 & 0.61 & 0.31 & 1.59 & 83.83 & \textbf{85.64} \\
Digits & 97.68 & 97.42 & 97.48 & 98.25 & 98.41 & 0.56 & 0.36 & 0.09 & 0.67 & 0.68 & 0.15 & 0.23 & \textbf{98.13} & 98.10 \\
Wine & 97.80 & 97.74 & 96.69 & 97.72 & 94.38 & 0.22 & 0.08 & 0.08 & 0.30 & 0.39 & 0.12 & 0.48 & 97.44 & \textbf{97.77} \\
Iris & 97.37 & 96.99 & 95.26 & 98.18 & 85.82 & 0.34 & 0.06 & 0.10 & 0.41 & 0.85 & 0.67 & 1.69 & 96.19 & \textbf{97.59} \\
\bottomrule
\end{tabular}
\end{table}

\section{Settings of the Published Products}
\label{app-products}

\paragraph{STFPM.}
We train one model per category with the published ResNet-18 teacher and student, input size and schedule. Four fifths of the normal images train the student and one fifth serves as references.
Table~\ref{tab-stfpm} gives the effect of anchoring each layer. The identity of Eq.~(\ref{eq-margin}) holds for pixels as well as for images. The median of a clean layer map is only 7 to 17\% of its maximum, so there is little offset to remove.
The sum of z-scores is no better than the product here, since no layer has a large offset.

\begin{table}[H]
\centering
\caption{Anchoring one layer in the product of STFPM. \emph{Gap} is the quality of the layer alone minus that of the product of the other two layers. \emph{Change} is the effect of the anchor on the full product, in points with 95\% intervals over categories.}
\label{tab-stfpm}
\footnotesize
\setlength{\tabcolsep}{1.5pt}
\begin{tabular}{@{}lrlrl@{}}
\toprule
& \multicolumn{2}{c}{MVTec AD} & \multicolumn{2}{c}{VisA} \\
\cmidrule(lr){2-3}\cmidrule(lr){4-5}
Layer & Gap & Change & Gap & Change \\
\midrule
\multicolumn{5}{l}{\emph{Image AUROC}} \\
1 & $-17.78$ & $-0.57$ {\scriptsize[$-$1.24, $-$0.11]} & $-5.10$ & $0.00$ {\scriptsize[$-$0.12, 0.12]} \\
2 & $-3.01$ & $-0.04$ {\scriptsize[$-$0.18, 0.10]} & $+0.37$ & $+0.07$ {\scriptsize[$-$0.02, 0.16]} \\
3 & $+7.42$ & $+0.48$ {\scriptsize[0.05, 1.04]} & $-7.00$ & $-0.66$ {\scriptsize[$-$1.19, $-$0.17]} \\
\midrule
\multicolumn{5}{l}{\emph{Pixel AP}} \\
1 & $-14.17$ & $-1.03$ {\scriptsize[$-$3.22, 0.59]} & $-6.81$ & $-0.17$ {\scriptsize[$-$0.85, 0.40]} \\
2 & $-6.38$ & $-0.28$ {\scriptsize[$-$0.50, $-$0.09]} & $-6.40$ & $-0.67$ {\scriptsize[$-$1.59, $0.00$]} \\
3 & $-4.26$ & $+0.47$ {\scriptsize[$-$0.47, 1.68]} & $-4.74$ & $-0.24$ {\scriptsize[$-$0.92, 0.55]} \\
\bottomrule
\end{tabular}
\end{table}

\paragraph{PatchCore.}
The memory is a greedy coreset with 1\% of the patches from four fifths of the normal images. The remaining fifth gives the reference medians.
WideResNet-50 uses its second and third stage on $224\times224$ crops with $3\times3$ pooling, as published. DINOv3 ViT-B/16 uses the concatenated outputs of blocks 4, 5, 7 and 10 on $448\times448$ inputs, with each block normalized to unit length. All runs use seed 0.
Table~\ref{tab-app-patchcore} gives the intervals. A sum of z-scores is worse than the product in every case, because it gives the weak factor full weight.

\begin{table}[h]
\centering
\caption{Change in mean image AUROC (points, 95\% intervals over categories) for the re-weighting of PatchCore against $s^*$ alone, and for anchoring one factor against the published product. \emph{Offset} is the reference median as a share of the largest test value, averaged over categories. The last column is the AUROC (\%) of the sum of reference z-scores.}
\label{tab-app-patchcore}
\footnotesize
\setlength{\tabcolsep}{4pt}
\begin{tabular}{llcccccc}
\toprule
& & & \multicolumn{2}{c}{Anchoring} & \multicolumn{2}{c}{Offset (\%)} & \\
\cmidrule(lr){4-5}\cmidrule(lr){6-7}
Encoder & Data & Re-weighting & $s^*$ & $w$ & $s^*$ & $w$ & Sum \\
\midrule
WRN50 & MVTec AD & $-0.11$ {\scriptsize[$-$0.28, 0.01]} & $+0.04$ {\scriptsize[$-$0.06, 0.17]} & $-56.86$ {\scriptsize[$-$63.82, $-$49.20]} & 50 & 98 & 97.63 \\
WRN50 & VisA & $-0.30$ {\scriptsize[$-$0.60, $-$0.05]} & $+0.19$ {\scriptsize[$-$0.19, 0.73]} & $-44.51$ {\scriptsize[$-$51.60, $-$36.96]} & 53 & 98 & 87.93 \\
DINOv3 & MVTec AD & $-0.08$ {\scriptsize[$-$0.16, $-$0.01]} & $+0.06$ {\scriptsize[0.01, 0.12]} & $-63.77$ {\scriptsize[$-$68.22, $-$59.35]} & 70 & 99 & 97.48 \\
DINOv3 & VisA & $-0.04$ {\scriptsize[$-$0.11, 0.03]} & $-0.05$ {\scriptsize[$-$0.16, 0.05]} & $-54.15$ {\scriptsize[$-$57.14, $-$50.97]} & 68 & 99 & 96.38 \\
\bottomrule
\end{tabular}
\end{table}

\paragraph{Anchoring.}
Anchoring $s^*$ changes the product by at most 0.2 points. The sign rule holds in 7 of the 8 anchors. Over the 54 pairs of a factor and a category, the rank correlation between quality gap and change is 0.92 for WideResNet-50 and 0.89 for DINOv3.

\paragraph{The weight of $w$ as a dial.}
Raising $w$ to a power $g$ keeps its order. Since $\log w^g=g\log w$, it multiplies the weight of $w$ in Eq.~(\ref{eq-loglin}) by $g$. Table~\ref{tab-app-dial} compares the measured AUROC of $w^g s^*$ with Eq.~(\ref{eq-pred}).
The formula is within 0.3 points for the published product and within 1 point at $g=2$. At larger powers it overstates the loss. It assumes that the scores of both classes spread equally, but the logarithm of $s^*$ varies 1.6 to 3.5 times as much on defective images as on normal ones.
With the measured mean and deviation of $\log(w^g s^*)$ in each class, which need labels, the Gaussian model stays within 2.1 points at every power.

\begin{table}[H]
\centering
\caption{Image AUROC (\%) of $w^g s^*$ for the two factors of PatchCore. The published product has $g=1$. \emph{Class deviations} replaces the common deviation in Eq.~(\ref{eq-pred}) with per-class deviations.}
\label{tab-app-dial}
\footnotesize
\setlength{\tabcolsep}{5pt}
\begin{tabular}{lllccccccc}
\toprule
& & & \multicolumn{7}{c}{Power $g$} \\
\cmidrule(l){4-10}
Encoder & Data & Rule & 1 & 2 & 4 & 8 & 16 & 32 & 64 \\
\midrule
WRN50 & MVTec AD & Measured & 98.47 & 98.33 & 97.67 & 94.92 & 86.67 & 71.65 & 57.52 \\
 & & Eq.~(\ref{eq-pred}) & 98.21 & 97.38 & 93.53 & 82.48 & 66.87 & 53.40 & 45.04 \\
 & & Class deviations & 97.84 & 97.67 & 97.09 & 94.88 & 87.08 & 71.90 & 57.30 \\
\midrule
WRN50 & VisA & Measured & 91.32 & 90.95 & 89.84 & 87.08 & 81.17 & 71.91 & 60.77 \\
 & & Eq.~(\ref{eq-pred}) & 91.14 & 90.26 & 87.58 & 80.57 & 68.90 & 58.11 & 51.41 \\
 & & Class deviations & 89.24 & 88.98 & 88.21 & 86.14 & 81.37 & 71.80 & 60.46 \\
\midrule
DINOv3 & MVTec AD & Measured & 99.09 & 99.02 & 98.73 & 97.26 & 88.37 & 66.45 & 46.64 \\
 & & Eq.~(\ref{eq-pred}) & 99.04 & 98.82 & 97.68 & 90.94 & 71.38 & 50.27 & 38.10 \\
 & & Class deviations & 99.33 & 99.26 & 98.97 & 97.37 & 88.46 & 66.43 & 46.78 \\
\midrule
DINOv3 & VisA & Measured & 98.08 & 97.97 & 97.62 & 96.47 & 91.20 & 75.68 & 59.45 \\
 & & Eq.~(\ref{eq-pred}) & 98.05 & 97.83 & 96.85 & 93.02 & 81.98 & 65.46 & 53.33 \\
 & & Class deviations & 98.61 & 98.58 & 98.40 & 97.32 & 91.49 & 75.41 & 59.22 \\
\bottomrule
\end{tabular}
\end{table}

\section{View and Item Rankings on Real-IAD}
\label{app-views}

We compare TARA with F, a 392-pixel five-bank ProCon detector \citep{chae2026procon}. The comparison measures the full system.

\begin{figure}[!htbp]
\centering
\includegraphics[width=\linewidth]{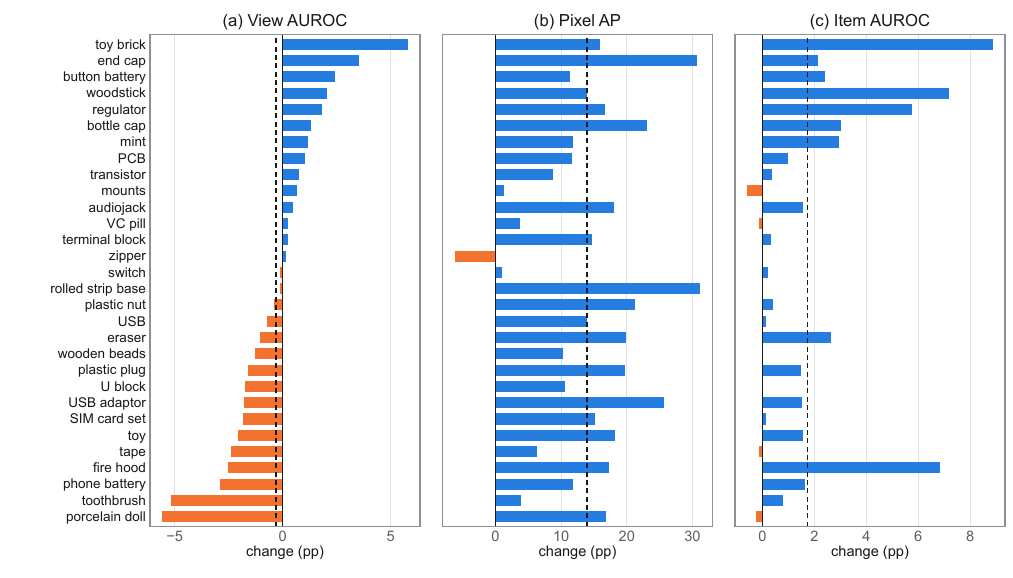}
\caption{Change from the 392-pixel ProCon reference F to TARA in each Real-IAD category at seed 0. Categories are sorted by the change in view AUROC. Blue marks gains, orange marks losses, and the dashed line is the mean over the 30 categories.}
\label{fig:tara30}
\end{figure}

Table~\ref{tab-primary} gives the full comparison.
On Real-IAD, TARA raises pixel AP by 13.937 points (29 of 30 categories) and item AUROC by 1.732 points (25 of 30). View AUROC changes by $-0.324$ points, with a category-level interval of [$-$1.146, 0.517] (Figure~\ref{fig:tara30}).
On KSDD2, image AUROC rises by 1.440 points [$-$0.038, 3.190] and pixel AP by 2.519 points [0.317, 4.985].

The pixel gain comes mainly from resolution. In a $2\times2$ comparison, moving from 392 to 896 pixels raises pixel AP by 4.607 points on MVTec AD and 6.322 on VisA, translated windows add 1.153 and 1.429, and neither reliably raises image AUROC (Appendix~\ref{app-res}).

Figure~\ref{fig:tara30} shows view AUROC, pixel AP and item AUROC for each category. One high view decides the score of an item, so item AUROC can rise while view AUROC falls.

\subsection{Views or Items}

Whether fusion is worth it depends on the unit of evaluation.
On single views of Real-IAD the unfused top mean reaches 92.773\%, more than every version of TARA.
For items, scored by their highest view, TARA is best with 97.546\% and the top mean falls to 96.283\%.
The factor suppresses high scores on some normal views. This helps a maximum over five views even when it hurts the ranking of single views.
For the pairs of detectors in Section~\ref{sec-test}, the advantage of the sum also holds when whole items are scored. There the mean AUROC over the 10 pairs rises from 94.81 to 95.43\%.

\subsection{Resolution and Translated Windows}
\label{app-res}
Table~\ref{tab-budget} recomputes the maps from stored residuals at two resolutions and two window counts.
\begin{table}[!htbp]
\centering
\caption{Input resolution and translated windows on the map before the lift, at seed 0. The upper part gives category means (\%), and the lower part gives main effects and their interaction in points.}
\label{tab-budget}
\begin{tabular}{lrrrrrr}
\toprule
 & \multicolumn{3}{c}{MVTec AD (15 categories)} & \multicolumn{3}{c}{VisA (12 categories)} \\
\cmidrule(lr){2-4} \cmidrule(lr){5-7}
Cell or Effect & I-AUROC & P-AP & AUPRO & I-AUROC & P-AP & AUPRO \\
\midrule
392, center & 99.666 & 75.148 & 95.036 & 98.474 & 56.752 & 93.939 \\
392, four & 99.601 & 76.781 & 95.419 & 98.293 & 58.662 & 94.765 \\
896, center & 99.717 & 80.235 & 96.236 & 98.361 & 63.555 & 96.057 \\
896, four & 99.694 & 80.908 & 96.421 & 98.246 & 64.504 & 96.302 \\
\midrule
Resolution main effect & $+$0.072 & $+$4.607 & $+$1.101 & $-$0.080 & $+$6.322 & $+$1.827 \\
Windows main effect & $-$0.045 & $+$1.153 & $+$0.284 & $-$0.148 & $+$1.429 & $+$0.536 \\
Interaction & $+$0.042 & $-$0.960 & $-$0.198 & $+$0.066 & $-$0.961 & $-$0.581 \\
\bottomrule
\end{tabular}
\end{table}

Resolution brings most of the gain in pixel AP, in 14 of 15 categories of MVTec AD and 11 of 12 of VisA.
Translated windows add less, but they help in every category. The two effects overlap, as the negative interaction shows.
The main effects on image AUROC stay within 0.15 points.
The lift adds 0.117 points of pixel AP on MVTec AD, 1.699 on VisA and 2.093 on Real-IAD.

\begin{figure}[!htbp]
\centering
\includegraphics[width=\linewidth]{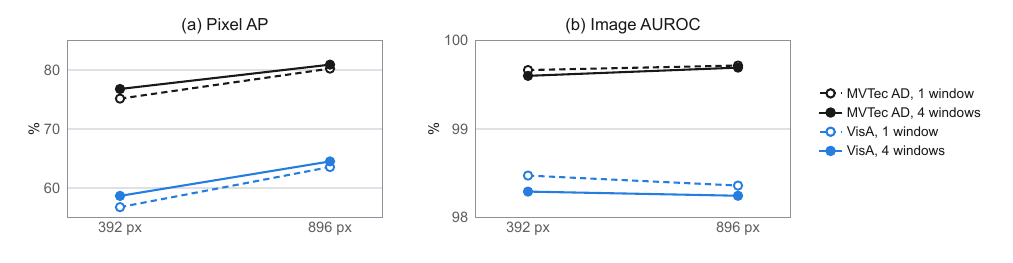}
\caption{The same unlifted scoring rule at two input resolutions and two window counts. One window uses the image center, and four windows add translated copies. Pixel AP rises with resolution on both benchmarks, but image AUROC does not consistently follow. The two panels use different vertical scales.}
\label{fig:taragrid}
\end{figure}

Figure~\ref{fig:taragrid} plots the absolute values in Table~\ref{tab-budget}. The two panels use different vertical scales.
\clearpage
\section{Maps of Individual Images}
\label{app-maps}

We rank categories by the change in pooled pixel AP from the 392-pixel center control to $Y$. In each benchmark, the first three columns use the largest, lower-median and smallest changes. Within each category we take the defective image with the lower-median AP change. The fourth column shows the largest individual loss. This selection uses labels only for retrospective illustration. The lift preserves pixel ranks within each image, so $G$ and $Y$ have identical within-image AP.
\begin{figure}[!htbp]
\centering
\includegraphics[width=\linewidth]{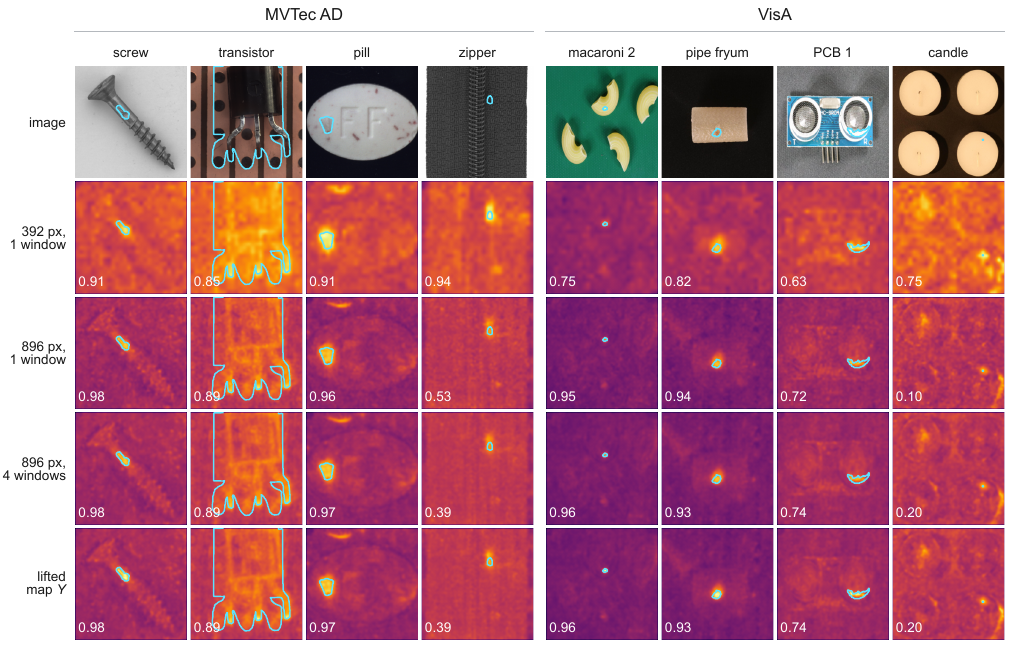}
\caption{Maps of eight images from the 392-pixel center control to the lifted map $Y$ at seed 0. The four maps of an image share one color scale. Cyan lines mark the evaluation mask, and white numbers give the pixel AP within that image. Zipper and candle show the largest individual losses.}
\label{fig:tarasteps}
\end{figure}

The candle example in Figure~\ref{fig:tarasteps} loses per-image AP even as pooled category AP improves. The numbers and contours use the evaluation grid. Reconstructing masks from the display crop gives IoUs from 0.84 to 0.98 on the four MVTec AD examples and from 0.25 to 0.84 on VisA. The lowest agreement occurs on candle. We therefore use the photographs for context only and avoid inferring boundary accuracy from these overlays.

\clearpage
\section{Overall Detection and Localization}
\label{app-overall}

How well does a detector both identify defective images and locate defects? We summarize seven category-averaged metrics from Table~\ref{tab-primary}. The image mean $I$ averages AUROC, AP and maximum F1. The pixel mean $P$ averages the same three metrics and AUPRO. The seven-metric mean is $(3I+4P)/7$. We average benchmarks equally. We compute these descriptive summaries from the reported values before rounding the means. Real-IAD item AUROC is reported separately because only Real-IAD has multiple views per item.

\begin{table}[H]
\centering
\caption{Detection and localization on MVTec AD and VisA (\%). The first eleven rows use the complete baseline table of the ProCon comparison \citep{chae2026procon}. The last row uses Table~\ref{tab-primary}. $M$ averages the seven metrics on each benchmark, and the final column averages both benchmarks; complete systems differ in encoders, resolutions, and rules.}
\label{tab-overall}
\small
\begin{tabular*}{\linewidth}{@{\extracolsep{\fill}}lrrrrrrr@{}}
\toprule
& \multicolumn{3}{c}{MVTec AD} & \multicolumn{3}{c}{VisA} & Both \\
\cmidrule(lr){2-4}\cmidrule(lr){5-7}
Configuration & $I$ & $P$ & $M$ & $I$ & $P$ & $M$ & Mean \\
\midrule
Dinomaly (ViT-B) & 99.57 & 82.74 & 89.95 & 98.26 & 74.78 & 84.85 & 87.40 \\
INP-Former (ViT-B) & 99.63 & 83.53 & 90.43 & 97.76 & 73.24 & 83.75 & 87.09 \\
PatchCore (WRN50)$^\dagger$ & 99.18 & 80.02 & 88.23 & 94.22 & 71.29 & 81.11 & 84.67 \\
PatchCore, matched (ViT-B) & 98.95 & 80.18 & 88.23 & 89.73 & 68.09 & 77.37 & 82.80 \\
AnomalyDINO (ViT-S) & 99.43 & 79.95 & 88.30 & 96.58 & 74.51 & 83.97 & 86.13 \\
AnomalyDINO (ViT-B) & 99.37 & 78.09 & 87.21 & 96.24 & 73.96 & 83.51 & 85.36 \\
SubspaceAD (ViT-L) & 98.75 & 82.83 & 89.65 & 96.71 & 76.17 & 84.97 & 87.31 \\
FastRecon (ViT-B) & 94.95 & 78.20 & 85.38 & 80.51 & 54.82 & 65.83 & 75.60 \\
MuSc (ViT-B) & 97.18 & 82.63 & 88.86 & 89.51 & 70.15 & 78.45 & 83.66 \\
ProCon, B=1 (ViT-B) & 99.55 & 85.03 & 91.25 & 97.70 & 76.84 & 85.78 & 88.52 \\
ProCon, B=5 (ViT-B) & 99.60 & 85.18 & 91.36 & 97.75 & 77.07 & 85.93 & 88.64 \\
\midrule
TARA & \textbf{100.00} & \textbf{87.95} & \textbf{93.11} & \textbf{98.31} & \textbf{81.65} & \textbf{88.79} & \textbf{90.95} \\
\bottomrule
\end{tabular*}
\end{table}

The comparison includes Dinomaly \citep{guo2025dinomaly}, INP-Former \citep{luo2025inpformer}, PatchCore \citep{roth2022patchcore}, AnomalyDINO \citep{damm2025anomalydino}, SubspaceAD \citep{lendering2026subspacead}, FastRecon \citep{fang2023fastrecon}, MuSc \citep{li2024musc} and ProCon. The matched PatchCore uses the storage budget of one-bank ProCon. $^\dagger$The WRN50 run uses a native $224\times224$ crop for VisA pixel metrics. The ProCon rows average three memory seeds. TARA uses seed 0. Both benchmarks informed development. This comparison measures complete systems with different encoders, input sizes and scoring rules.

\paragraph{Sensitivity to aggregation.}
TARA has the highest image mean and pixel mean on each benchmark in Table~\ref{tab-overall}. Any convex combination of these two means therefore gives the same winner. Giving detection and localization equal weight gives 91.98 for TARA and 89.90 for the runner-up, five-bank ProCon.

\paragraph{Four benchmarks.}
Against the seed-0 reference F in Table~\ref{tab-primary}, the seven-metric means for TARA and F are 93.11 and 91.34 on MVTec AD, 88.79 and 85.94 on VisA, 83.83 and 80.38 on Real-IAD, and 86.27 and 84.10 on KSDD2. The averages across benchmarks are 88.00 and 85.44. On Real-IAD, higher localization performance offsets a lower mean on individual views. Appendix~\ref{app-views} separates the effect of resolution from the change in scoring.

\paragraph{Published multi-class results.}
For context, the seven-metric means computed from Tables 2 and 4 of \citet{guo2026dinomaly2} for Dinomaly2-L are 90.47, 86.04 and 80.19 on MVTec AD, VisA and Real-IAD. We keep these multi-class results separate because TARA uses category-specific references.

\end{document}